%% file: main.tex
\documentclass{article}

\usepackage{iclr2027_conference,times}
\usepackage{amsmath}
\usepackage{amssymb}
\usepackage{array}
\usepackage{booktabs}
\usepackage{flafter}
\usepackage{graphicx}
\usepackage{hyperref}
\usepackage{needspace}
\usepackage{placeins}
\usepackage{url}
\usepackage{xcolor}
\usepackage{colortbl}

\definecolor{citeblue}{HTML}{005A9C}
\definecolor{tblgroup}{HTML}{EDF2F7}
\hypersetup{
  colorlinks=true,
  citecolor=citeblue,
  linkcolor=citeblue,
  urlcolor=citeblue,
  pdftitle={How World Models Misjudge Actions: A Case Study of LeWM},
  pdfauthor={Yingjie Lei},
}

\newcolumntype{L}[1]{>{\raggedright\arraybackslash}p{#1}}
\graphicspath{{figures/}}

\title{How World Models Misjudge Actions: A Case Study of LeWM}

\author{Yingjie Lei \\
Johns Hopkins University \\
\texttt{ylei25@jh.edu}}

\iclrfinalcopy

\begin{document}

\raggedbottom

\maketitle

\begin{abstract}
World models guide planning by comparing predicted action consequences, yet the distinctions they make need not match those that matter for execution. We study this mismatch in LeWorldModel (LeWM) across Reacher, TwoRoom, Cube, and PushT through matched candidate executions and controlled interventions on physical states, commands, scoring, and output formation. Across all four tasks, realized-endpoint scoring ranks candidates better than predicted-endpoint scoring, and interventions reveal mismatches in both directions. Cube's action encoder nearly ignores differences that move the object, whereas TwoRoom predictions respond to command differences discarded by execution clipping. Reacher's single-frame input conceals velocities that alter future motion, and PushT scoring cross terms involving orientation edits and prediction error can reinforce or offset physical misrankings. Elite averaging can pass ignored action differences into execution or break equivalence between interchangeable commands, altering success without changing selected members. Guided by these diagnoses, three training-free planner changes improve 50-step success in Cube, Reacher, and PushT, whereas tested architectural and training changes yield no reliable gain over their controls. Beyond LeWM, realized-endpoint scoring also improves ranking over predicted endpoints for both DINO-WM and JEPA-WM on Wall and for JEPA-WM on PushT.
\end{abstract}

\section{Introduction}
\label{sec:introduction}

Visual world models guide planning by predicting action consequences and comparing them with a goal \citep{zhou2025dinowm,terver2026jepawms,maes2026leworldmodel}. We ask whether they preserve the physical distinctions that determine those consequences, and how scoring and output formation use these distinctions. An action change barely registered by the model may alter object motion; a command change discarded during execution may still alter prediction. Distinguishing outcomes and judging which action to execute are separate requirements.

Predictive objectives can diverge from control performance \citep{lambert2020objective}, and latent-planning studies diagnose scoring metrics, execution interfaces, and physical intervention responses \citep{li2026beyond,vesessook2026hiddenfailure,vakalis2026interventiongap}. We trace specific physical distinctions through these computations: which are absent from the input, nearly removed by encoding, or retained despite execution equivalence, and how their treatment affects preferences and outputs.

Using fixed LeWM models on Reacher, TwoRoom, Cube, and PushT, we compare physical and model responses through actual execution. Interventions follow three behavioral paths: rescoring and reselecting candidates, replacing commands within fixed elites, and executing a fixed output from different hidden states. The analyses yield three connected findings.

\textbf{Model distinctions can misalign with physical consequences in both directions.} In Cube, action differences nearly ignored by the encoder change object motion. In Reacher, identical single-frame inputs conceal different velocities, and the shared prediction usually lies closer to the zero-velocity outcome. Conversely, TwoRoom predictions respond to command differences that execution clips away.

\textbf{Scoring can use physical distinctions in ways that misorder actions.} Removing execution-irrelevant command differences in TwoRoom improves average prediction and ranking, yet some rankings worsen. In PushT, physically edited references separately test how the orientation-edit residual and prediction error align with the remaining goal discrepancy. Removing these directional interactions shifts preferences both ways, identifying terms that reinforce or offset misrankings.

\textbf{Output formation can change which distinctions matter in execution.} In Cube, a common model-insensitive action displacement changes success despite unchanged elite membership and order. In TwoRoom, individually execution-equivalent replacements can change the averaged action and its success. Their gains and losses differ from those obtained through rescoring and reselection.

In TwoRoom, removing execution-irrelevant command differences improves fixed-pool rankings across additional weight variants and models retrained with different seeds, while separate closed-loop tests yield no observed success gain; local judgment improvements therefore need not survive replanning and output formation. Guided by our diagnoses, three training-free changes to planner input or output improve 50-step success in Cube, Reacher, and PushT, whereas tested architectural and training modifications yield no reliable gain over their controls (Section~\ref{sec:deployable-and-training}). Finally, while the concrete mechanisms we trace are tied to LeWM's design and interfaces, the scoring-level mismatch also appears in DINO-WM and JEPA-WM, which encode actions at full rank (Section~\ref{sec:cross-model}).

\section{Related Work}
\label{sec:related-work}

\paragraph{Representations and physical distinctions.} Visual planning relies on pretrained or jointly learned representations \citep{zhou2025dinowm,terver2026jepawms,maes2026leworldmodel}, where predictive objectives can diverge from downstream control \citep{farahmand2017valueaware,lambert2020objective,grimm2020valueequivalence}. Recent work grounds latents in physical state and counterfactual actions \citep{zeng2026phylatent}, examines state transitions under distinct actions \citep{yan2026forward}, infers motion from observation--action histories \citep{jiang2026flowmo}, and shapes action-conditioned representations via inverse dynamics or physical supervision \citep{zhang2026deltajepa,ivashkov2026sensorimotor,boylan2026nogaussian,zhu2026spectraltarget}. We test both consequential action changes nearly ignored by encoding and command changes discarded during execution.

\paragraph{Scores, action preferences, and intervention diagnostics.} Prior diagnostics compare shared-candidate rankings, metric alignment, and readout versus goal-distance use \citep{li2026beyond,hu2026scale,wang2026metricalignment,singh2026objectivebottleneck}, evaluate matched or real rollouts \citep{huang2026trajlewm,liu2026djepa,quevedo2026worldgym,yuan2026beyondvisual}, and test whether models capture and propagate physical interventions \citep{vakalis2026interventiongap,thorpe2026physicallyviable,yu2026decisionevaluation}. We trace how prediction-error direction, orientation-edit cross terms, and elite averaging turn model distinctions into executed decisions.

\paragraph{Planning interfaces and output formation.} Planning interfaces shape how scores become actions, including terminal-state matching and post-optimization action projection \citep{pham2026leap}, scoring horizons and executed prefixes \citep{vesessook2026hiddenfailure}, and the distinction between evaluated sequences and the elite mean in iCEM \citep{pinneri2021icem}. We separate fixed-pool rescoring from command changes within fixed elites, showing how encoder-insensitive displacements in Cube and execution-equivalent replacements in TwoRoom alter executed means without changing selected members. Appendix~\ref{app:related-work} details further connections.

\section{Study Design}
\label{sec:study-design}

We compare model judgments with actual execution and trace controlled interventions through selection, output formation, and behavior (Figure~\ref{fig:study-design}).

\input{figures/study_design/study_design}

\subsection{World-Model Planning}
\label{sec:native-planning}

We study fixed LeWM checkpoints \citep{maes2026leworldmodel} in four tasks. Reacher targets a joint configuration, TwoRoom an agent position, and Cube a three-dimensional block position. PushT targets the agent position, block position, and block orientation. The planner observes images; physical states determine success. Appendix~\ref{app:evaluation-details} gives the task criteria and restoration conditions.

All evaluated systems plan with the cross-entropy method (CEM), each using its native planning configuration. On each planning call, CEM ranks sampled action sequences by predicted squared distance to the goal representation. Model commands can differ from executed commands; TwoRoom clips them before execution.

In the main LeWM analysis, a query $q$ specifies an initial state, observation $o_{q0}$, and goal image $g_q$, and we audit the first call's final pool of $N=300$ candidates. Each $\mathbf{a}_{qi}$ contains 25 environment actions, processed as five blocks of five (the cross-model audits in Section~\ref{sec:cross-model} use each model's native 30-step horizon). With $W=25$, image encoder $E$, and endpoint predictor $F_W$,
\begin{equation}
\hat z_{qi}(W)=F_W(o_{q0},\mathbf{a}_{qi}),\qquad z_q^g=E(g_q).
\label{eq:world-model-rollout}
\end{equation}
The native planner averages the $K=30$ lowest-cost sequences, indexed by $\mathcal{E}_q(c)$:
\begin{equation}
\mathbf{a}_q^{\mathrm{mean}}(c)=\frac{1}{K}\sum_{i\in\mathcal{E}_q(c)}\mathbf{a}_{qi}.
\label{eq:selected-outputs}
\end{equation}
This mean can differ from every candidate; we therefore execute it separately to measure its outcome.

\subsection{Matching Predictions to Physical Outcomes}
\label{sec:matched-outcomes}

The main ranking comparison evaluates every candidate at exactly environment step $W=25$, the model's prediction endpoint. We execute each fixed candidate from the same initial state for all 25 steps, even if it reaches the goal earlier. With $z_{qi}(W)=E(o_{qi}(W))$, the physical-endpoint and predicted-endpoint costs are
\begin{equation}
c_{qi}^{\mathrm{real}}=\|z_{qi}(W)-z_q^g\|_2^2,\qquad
c_{qi}^{\mathrm{pred}}=\|\hat z_{qi}(W)-z_q^g\|_2^2.
\label{eq:outcome-costs}
\end{equation}
To match the model's step-25 prediction, the main ranking label records whether the candidate's state at step 25 satisfies the success criterion. An earlier success event is not used as an additional label: it counts only if the step-25 state is also successful. This label forms the success--failure pairs in Table~\ref{tab:native-rankings}. Behavioral comparisons separately ask whether an output succeeds at any time within 25 or 50 steps, with native execution stopping at first success. Appendix~\ref{app:complete-results} and Table~\ref{tab:outcome-references} report the separate within-window comparison using success-or-timeout endpoints.

\subsection{Three Intervention Paths}
\label{sec:controlled-comparisons}

We change one stage at a time to see how a model distinction reaches behavior. Realized outcomes provide the comparison target, and controls test whether an effect comes from the targeted change rather than an arbitrary perturbation (Section~\ref{sec:information-analysis}).

The first path changes candidate scores, selects a new top 30, and averages their original commands. The second keeps the selected candidates and their order fixed but edits their commands before averaging. The third keeps the output command fixed but changes the initial physical state. These paths separate changes in selection, output formation, and execution. Cube's component exchanges and common displacements are separate tests (Sections~\ref{sec:physical-distinctions} and~\ref{sec:elite-aggregation}).

Paired branches share the same initial state unless the state itself is changed. Appendix~\ref{app:output-rule-comparison} gives output-rule and subsequent-replanning comparisons.

\subsection{Samples and Measures}
\label{sec:decision-metrics}

Our main metric asks whether lower costs go to candidates that succeed at step 25 rather than those that fail. For each success--failure pair, the ordering receives 1 if correct, 0.5 if tied, and 0 if reversed. We average first within each query and then equally across queries, separately for the two costs in Equation~\ref{eq:outcome-costs}. All-success or all-failure pools contain no such pairs, so their concordance is undefined.

The base comparison uses 150 queries per task. Separate mechanism groups contain 128 additional Cube evaluation episodes, 512 each for Reacher and TwoRoom, and 2,048 for PushT. A further TwoRoom planning study uses 256 episodes; two additional weight variants reuse its native first-call candidate pools for fixed-pool scoring and run separate closed-loop searches. TwoRoom's exact clipping equivalence permits input, aggregation, and replanning tests without retraining the model, while the two additional local weights permit a limited checkpoint comparison. Conditions are paired within episodes, and applicable subsets retain their own denominators. In the 512-episode Reacher study, tests follow two fixed candidates per episode (Appendix~\ref{app:mechanism-details}).

Mechanism measures follow their physical question. The 512-episode TwoRoom analysis uses step-25 success and failure. PushT compares whether one endpoint is no worse in agent position, block position, and orientation and better in at least one, even when the binary labels match. Its misranking rate counts strict reversals and keeps ties separate. Behavioral results use execution distance or paired success gains and losses within the stated window.

\section{How Action Judgments Are Formed}
\label{sec:information-analysis}

Lower prediction error need not improve action ranking. We compare predicted and realized scores on fixed candidate pools, then trace which differences the model retains and how prediction errors and physical discrepancies enter the score.

\subsection{Action Judgments from Realized and Predicted Outcomes}
\label{sec:realized-discrimination}
\label{sec:imagined-discrimination}

Before isolating mechanisms, we compare two scores for exactly the same candidates. One uses each candidate's realized representation at step 25; the other uses the model's predicted representation. Candidates, goals, the native squared-distance rule, and step-25 success labels remain fixed (Section~\ref{sec:decision-metrics}).

Realized-endpoint scores rank step-25 success better in all four tasks, with all four adjusted intervals above zero (Table~\ref{tab:native-rankings}). This diagnoses endpoint scoring on a fixed pool, not policy success; both scores retain the encoder's geometry and neither is a physical success oracle.

\input{tables/native_rankings}

Under the separate success-within-25 definition, scoring observations at success or timeout favors successful actions in Reacher, Cube, and PushT after correction; TwoRoom remains inconclusive (Table~\ref{tab:outcome-references}). Because its mixed-query populations differ, we do not pool it with the step-25 comparison. With success-within-25 labels and representations evaluated at step 25, switching from predicted to realized scores produces more reversed-to-correct than correct-to-reversed pairs in every task. Geometry checks further show that poorer ranking need not mean less representation separation (Appendices~\ref{app:complete-results} and~\ref{sec:prediction-geometry}).

The gap is not specific to the first planning call. Extending native planning to 100 steps with replanning every 25 steps, we audited later pools in the same way. Point estimates of the realized-minus-predicted gap stay positive at every estimable later call, with adjusted intervals above zero in Reacher at calls 2--4 (0.217, 0.202, and 0.119), in PushT at calls 2--3 (0.248 and 0.383), and in TwoRoom at call 3 (0.291); most later Cube pools contain no successful candidate. Appendix~\ref{app:later-calls} gives the full results and coverage.

\subsection{Which Physical Differences Reach the Model?}
\label{sec:physical-distinctions}

World models can treat consequential actions as nearly identical or distinguish commands that execution treats as equivalent. Figure~\ref{fig:mechanism-atlas} illustrates both directions and hidden state information that changes the future without changing the current observation.

\input{figures/mechanism_atlas}

In Cube, each normalized five-action block is a 25-dimensional vector, but the first action layer (matrix $W$ in Figures~\ref{fig:mechanism-atlas}--\ref{fig:mechanism-support}) maps it to only 10 dimensions. It therefore retains a 10-dimensional row-space component $a_R$ and maps the remaining 15-dimensional null-space component $a_N$ to zero, with $a=a_R+a_N$. For the two lowest-cost candidates, we exchange $a_N$ block by block while fixing $a_R$, then inverse-normalize and execute with native limits; a control exchanges $a_R$ while fixing $a_N$.

Across 128 nonoverlapping evaluation episodes after an initial 32, null-space exchanges changed predictions and costs only near numerical precision, whereas retained-component changes produced much larger responses. Maximum block-position separation over shared times and both exchanges averaged 4.47\,cm (95\% interval: 3.42--5.60\,cm), including 12 exact zeros and three machine-precision effects; equal-norm bounded controls also produced early physical changes without activating native limits (Appendix~\ref{app:action-exchanges}). These effects extend beyond the two lowest-cost candidates: replacing each candidate's $a_N$ with those of eight other candidates from the same pool changes step-25 success in 13.3\% of 360,000 executions.

Whether these directions are ignored depends on the action encoder. We retrained Cube models from scratch at two seeds with three encoders: the original 10-dimensional design, a full 25-dimensional encoder, and a restricted 25-dimensional encoder whose input is first projected onto the public model's 10-dimensional retained component. On 750 action pairs differing only in the public model's null-space component (105 of which differ in step-25 success), both full encoders change predictions for every pair (750/750), whereas both restricted encoders, like the public model, change predictions for none beyond numerical tolerance (0/750). Appendix~\ref{app:cube-architecture} reports these models and their closed-loop results.

Reacher exposes information absent from the observation. Because the single frame contains no joint velocities, preserving, reversing, or zeroing them leaves the observation, goal, actions, and prediction identical while real trajectories diverge. In 484 of 512 additional evaluation episodes (94.5\%), both fixed candidates' first five-step predictions are closer to the encoded zero-velocity outcome than to the original-velocity outcome. Distinguishing these futures requires visual history or proprioceptive velocity.

TwoRoom encodes unclipped commands, whereas execution clips each component to $[-1,1]$. Removing excess magnitude preserves execution but changes prediction: episode-averaged squared error decreases in 505 of 512 additional episodes and increases in seven; an equal-magnitude orthogonal control increases it throughout in the 16 initial episodes (Appendix~\ref{app:mechanism-details}). Better training-distribution alignment may also contribute to the reduction; the control does not isolate this explanation. The execution equivalence itself is exact.

\subsection{How Prediction Errors Change Preferences}
\label{sec:prediction-preferences}

Of 512 additional TwoRoom evaluation episodes, 354 contain both successful and failed candidates at step 25. Removing excess magnitude lowers their mean misranking rate by 3.72 percentage points: 224 improve, 127 worsen, and three are unchanged. The other 158 lack comparable pairs.

Goal-distance scoring depends on error direction as well as magnitude. For one candidate, let $z$ be its realized representation, $z^g$ the goal representation, and $e=\hat z-z$ its prediction error. Then
\begin{equation}
\underbrace{\|\hat z-z^g\|_2^2}_{\text{predicted cost}}
=\underbrace{\|z-z^g\|_2^2}_{\text{realized cost}}
+\underbrace{2(z-z^g)^\top e}_{\text{directional error term}}
+\underbrace{\|e\|_2^2}_{\text{squared error}}.
\label{eq:prediction-cost-decomposition}
\end{equation}
When the prediction error points along the realized goal residual, the directional term raises cost; when it points toward the goal, the term lowers cost. For two candidates, their predicted cost difference adds the differences in these directional and squared-error terms to their realized-cost difference, which can reverse their ordering.

In an initial-study pair, both candidates' squared prediction errors decrease, yet the failed candidate becomes preferred: its squared error decreases more, and the directional term also shifts against the successful candidate. Other reversals expose incorrect realized-cost preferences previously offset by prediction error (Appendix~\ref{app:mechanism-details}). Accuracy alone therefore does not determine preferences.

Canonicalizing commands produces a similar average ranking gain in two additional checkpoints with different weights: query-equal concordance rises from 0.7385 to 0.8438 and from 0.7472 to 0.8421 across 164 mixed queries per checkpoint, although 26 and 37 queries worsen (Appendix~\ref{app:planning-extensions}). It also recurs under training randomness: in two TwoRoom models trained from scratch with different seeds, clipping commands before scoring raises concordance from 0.738 to 0.812 and from 0.726 to 0.814 (Appendix~\ref{app:tworoom-seeds}). Both 256-pool checkpoint analyses score step-25 endpoints against success at any time within the 25-step window.

\subsection{Physical Factors and Prediction Errors in PushT}
\label{sec:physical-factor-scoring}

PushT success depends on agent position, block position, and block orientation. At step 25, one candidate physically dominates another if it has no greater error on any of these three quantities and is strictly better on at least one. Assigning the dominated candidate a lower predicted cost is a strict misranking, even when both candidates share the same binary success label; we count ties separately.

To isolate two interactions inside the score, we take each realized endpoint, keep all positions fixed while setting only the block orientation to its goal angle, and render this static image to obtain its encoded reference $y$. References are contact-free and in bounds; the static edit does not test dynamical reachability. Following Figure~\ref{fig:mechanism-support}(d), let $r=z-y$ denote the edit-associated representation difference, $e=\hat z-z$ the prediction error, and $d=y-z^g$ the goal difference remaining after editing. Neither $r$ nor $d$ is a direct physical coordinate measurement.

Because $\hat z - z^g = r + e + d$, the predicted cost in Equation~\ref{eq:outcome-costs} expands as
\begin{equation}
c^{\mathrm{pred}} = \underbrace{\|r+e\|_2^2+\|d\|_2^2}_{\text{held fixed}} + \underbrace{2r^\top d}_{A} + \underbrace{2e^\top d}_{B}.
\label{eq:physical-cross-terms}
\end{equation}
Term $A$ measures how the orientation-edit difference aligns with the remaining goal difference, while term $B$ measures how the prediction error aligns with that same residual. Each term raises predicted cost when its two vectors align and lowers cost when they oppose, so candidate-specific alignments can reverse rankings even with the squared terms held fixed. Because $A$ also enters the realized cost $\|z-z^g\|_2^2=\|r\|_2^2+\|d\|_2^2+A$, it cancels in the realized-minus-predicted difference, whereas $B$ enters only the predicted cost.

\input{figures/mechanism_support}

\input{tables/mechanism_evidence}

We test oracle interventions that remove $A$, $B$, or $A+B$, or double $A+B$, holding squared terms, actions, goals, and labels fixed (Figure~\ref{fig:mechanism-support} and Table~\ref{tab:mechanism-evidence}). Of 2,048 evaluation episodes, 396 pools have valid references for all 300 candidates and at least one nonzero orientation edit. Removing $B$ lowers mean misranking by 14.60 percentage points (improving 323 pools, yet worsening 73), removing $A$ lowers it by 2.62 points, and removing $A+B$ yields the largest drop (19.15 points); doubling $A+B$ reverses the average effect (Table~\ref{tab:pusht-cross-terms}). Every intervention retains counterexamples, showing that either term can reinforce or offset wrong preferences rather than acting uniformly. Removing $A$ from realized costs also improves rankings on average, with reversals across episodes.

In 69 all-valid zero-edit pools ($A=0$), removing $B$ alone still lowers mean misranking by 15.17 percentage points. Another 1,393 pools have partial references and 190 have none, with higher native success in complete pools than in partial pools (332/396 versus 974/1,393; Table~\ref{tab:pusht-strata}), so these effects remain conditional on reference eligibility. Appendix~\ref{app:pusht-coverage} reports coverage and intervals.

\subsection{LeWM Ranking Attribution}
\label{sec:lewm-attribution}

To quantify how much of the realized-minus-predicted concordance gap each LeWM mechanism closes, we split each candidate's predicted cost into its realized cost, the designated mechanism term (Reacher velocity, Cube null space, and TwoRoom command excess, Sections~\ref{sec:physical-distinctions}--\ref{sec:prediction-preferences}; PushT term $B$, Section~\ref{sec:physical-factor-scoring}), and the remaining prediction error. Within each attribution cohort, correcting only the designated mechanism closes most of the fixed-pool ranking gap: 78\% in Reacher, 82\% in Cube, 67\% in TwoRoom (adjusted interval $[20\%,96\%]$, reflecting its small 0.056 base gap), and 69\% in complete-reference PushT, with all adjusted intervals above zero.

The mechanism and remaining-error corrections are not additive. In Cube, correcting only the remaining errors closes 49\% of the gap; in complete-reference PushT, those errors had partially offset term $B$, so correcting them alone lowers concordance from 0.694 to 0.582. In partial-reference PushT pools, where only eligible candidates can be corrected, removing $B$ closes 14\% of the gap. Appendix~\ref{app:mechanism-contributions} (Table~\ref{tab:mechanism-ranking}) defines each correction and reports all four scores.

\subsection{Cross-Model Scoring}
\label{sec:cross-model}

While the concrete mechanisms above are tied to LeWM's design, the scoring-level mismatch appears beyond LeWM. We repeated the first-call audit with DINO-WM \citep[reproduction weights from \citealp{terver2026jepawms}]{zhou2025dinowm} and JEPA-WM \citep{terver2026jepawms}, which encode actions at full rank and plan with CEM over 30 steps. On Wall (2-D navigation), realized scoring raises concordance from 0.693 to 0.998 for DINO-WM and 0.686 to 0.991 for JEPA-WM; on PushT, JEPA-WM shows a similar gap (0.679 to 0.951, 13 mixed pools, adjusted interval above zero), whereas DINO-WM moves from 0.798 to 0.868 (adjusted gap interval $[-0.016, 0.145]$).

Decomposing the visual score via Equation~\ref{eq:prediction-cost-decomposition} confirms that error direction shapes these rankings. On Wall, removing the directional term brings concordance near realized levels (0.977 and 0.973), whereas removing squared error drops it to 0.191 and 0.255. On PushT, removing the directional term helps JEPA-WM (0.917) but slightly lowers DINO-WM (0.770, interval crossing zero), so the pattern varies by model and task. On Metaworld reach-wall, only one DINO-WM pool and no JEPA-WM pools contain both successes and failures; with oracle first-call scoring and native replanning thereafter, JEPA-WM succeeds in 20/48 episodes, up from 9/48 (Table~\ref{tab:cross-system-behavior}). Appendix~\ref{app:cross-system} (Tables~\ref{tab:cross-system-ranking} and~\ref{tab:cross-system-behavior}) gives full results.

We return to LeWM to ask how candidate scores shape the action that CEM executes, and whether changing commands within the same elites can change which episodes succeed within 25 steps.

\section{When These Differences Affect Actions}
\label{sec:behavior-analysis}

Three paths test behavior: rescore and reselect in TwoRoom and PushT, edit fixed elites in Cube and TwoRoom, and execute a fixed output from changed Reacher states. In fixed final pools, TwoRoom input canonicalization changes top-30 membership and mean in all 512 episodes; oracle removal of $B$ does both in all 396 complete-reference PushT pools. Execution tests whether those output changes affect success.

\subsection{What Averaging Preserves and Changes}
\label{sec:elite-aggregation}

Averaging can pass nearly ignored action differences into execution or break candidate-level execution equivalence. In Cube, adding the same null-space displacement to every elite keeps membership and order fixed and changes predictions and costs only near numerical precision, yet shifts the mean and can change trajectories. This differs from the pairwise exchanges in Section~\ref{sec:physical-distinctions}.

In TwoRoom, we remove command excess from fixed top-30 elites before averaging. Each candidate executes identically after clipping, yet averaging before clipping turns scalar pairs (2, 0) and (1, 0) into 1 and 0.5, respectively. This yields three gains and five losses in 512 paired episodes, with an adjusted interval crossing zero (Table~\ref{tab:behavior-summary}).

\input{tables/behavior_summary}

\subsection{From Physical Changes to Task Success}
\label{sec:success-boundaries}
\label{sec:closed-loop-intervention}

Behavior depends on which interface changes (Table~\ref{tab:behavior-summary}). Clipping in TwoRoom and removing $B$ in complete-reference PushT change every selected mean, yet flip success in only 24/512 and 24/396 episodes; only removing $B$ (and $A+B$) in complete-reference PushT yields a positive adjusted interval, whereas TwoRoom and partial-reference PushT include zero. Adjusted intervals for fixed-member edits in TwoRoom and Cube include zero, while zeroing Reacher's velocity under a fixed output gives 216 gains and 21 losses (changing state, not output).

Separate 256-episode TwoRoom replanning tests show no 25- or 50-step adjusted effect or interaction excluding zero for input/output canonicalization. For checkpoint A, fixed-pool concordance rises from 0.7385 to 0.8438, yet canonical-input search shifts 50-step success from 217/256 to 208/256 ($[-11.35,4.56]$ pp; Table~\ref{tab:tworoom-variants}). Output-rule and CEM variants give no uniform gain (Table~\ref{tab:tworoom-extensions}); Table~\ref{tab:closed-loop-outcomes} alters first-call scores only. Better rankings need not improve success.

A first-call correction must also survive later native replanning. With first-call score corrections, Reacher and PushT gains shrink from 34.0 and 5.6 pp at 25 steps to 9.3 and 1.5 pp at 50 steps (adjusted intervals crossing zero); in TwoRoom, the native planner later solves 13 of the 20 episodes rescued early. Appendix~\ref{app:mechanism-contributions} reports these comparisons.

\subsection{Deployable Inference-Time and Training-Based Interventions}
\label{sec:deployable-and-training}

\textbf{Training-free changes.} Guided by the LeWM diagnoses, three decision-time changes improve 50-step success over five planner seeds, with positive gains under every seed and adjusted intervals above zero: projecting Cube's output onto $a_R$ at every call ($+6.13$ pp), giving Reacher past observations and actions at replanning ($+11.87$ pp), and calibrating PushT predictions online with the prior segment's error ($+2.53$ pp, adjusted interval $[0.13, 5.60]$). Repeating the current frame with the same past actions retains most of the Reacher gain (93.47\% vs.\ 94.27\%; $+0.80$ pp, nominal 95\% interval $[-1.20, 2.93]$). In TwoRoom, clipped-command reranking yields $-0.78$ pp ($[-2.27, 0.55]$), while projected CEM lowers success by 12.50 pp (Appendix~\ref{app:deployable}).

\textbf{Architectural and training changes.} In contrast, tested architectural and training modifications yield no reliable planning gain over their controls. In Cube, retraining a full 25-dimensional action encoder restores responses to all 750/750 null-space pairs (Section~\ref{sec:physical-distinctions}), yet neither improves change prediction over predicting no change ($E_\Delta/E_0 = 1.000, 1.007$) nor shows a reliable 50-step gain over the matched retrained encoder ($-0.53, -2.93$ pp, adjusted intervals crossing zero; Appendix~\ref{app:cube-architecture}). In TwoRoom, fine-tuning on execution-equivalent out-of-bounds commands lowers 50-step point estimates relative to matched plain fine-tuning at both seeds ($-3.52$ pp, $[-7.34, -0.08]$; $-2.19$ pp, $[-5.59, 0.94]$), with only the first interval excluding zero. In PushT, plain fine-tuning raises development success from 53/64 to 58/64; three $B$-loss variants (56, 57, and 51/64) and a $B$-prediction head (51/64) fall below that control and do not advance to testing (Appendix~\ref{app:training-repairs}).

\section{Discussion and Conclusion}
\label{sec:conclusion}

Tracing physical distinctions from input through scoring and elite averaging explains why local ranking audits and closed-loop planning diverge. In Cube, model-ignored action components still enter execution through the elite mean; in TwoRoom, individually execution-equivalent commands cease to be equivalent once averaged. Evaluating world models for control therefore requires checking both candidate-level judgments and the physical consequences of the executed output.

Three inference-time changes improved 50-step success, whereas tested architectural and training changes yielded no reliable planning gain over their controls: widening Cube's encoder restores sensitivity without accurate change prediction, TwoRoom equivalence fine-tuning lowers point estimates of success, and PushT $B$-targeted training does not beat plain fine-tuning on development episodes. Measured velocity for Reacher and goal-relative scores \citep{pham2026leap} remain open.

Two scope boundaries qualify these findings. First, the concrete mechanisms we isolate (Cube's rank-10 projection, TwoRoom's unclipped encoding, Reacher's single-frame input, and PushT's orientation-edit cross terms) are tied to LeWM's design, whereas the scoring-level mismatch also appears in DINO-WM and JEPA-WM, whose internal mechanisms we did not trace. Second, all evaluated systems plan with CEM; how scoring and output formation interact under gradient-based planners or distilled policies remains untested. These results motivate evaluating each interface through the executed action, rather than local prediction or ranking metrics alone.

\clearpage

\subsection*{AI use statement}

Generative AI tools were used to improve and review analysis and evaluation code initially written by the author; provide feedback on experimental methodology and result interpretation; and support literature search and summarization, manuscript organization and drafting, language editing, figure and table preparation, and \LaTeX{} formatting. They were not used to generate experimental data or reported results. The author defined the research questions and experimental protocols, developed the original code, verified reported results against recorded experimental artifacts, and made the final decisions on evidence interpretation and claims. The author reviewed all work involving generative AI and takes responsibility for the final content.

\subsection*{Reproducibility statement}

Appendix~\ref{app:system-configuration} specifies the fixed models, input processing, and planning configuration. Appendix~\ref{app:evaluation-details} describes task predicates, sampling, state restoration, and replay checks; Appendices~\ref{app:readout-statistics} and~\ref{app:mechanism-details} give the statistical procedures and task-specific interventions. Appendix~\ref{app:additional-analyses} gives the protocols for the later-call, attribution, cross-model, deployment, and retraining analyses.

\bibliography{references}
\bibliographystyle{iclr2027_conference}

\clearpage
\appendix

\section*{Appendix Contents}
\begin{itemize}
\setlength{\itemsep}{1pt}
\item \textbf{Appendix~\ref{app:evaluation-details}: Task Definitions and Evaluation Details} --- models, inputs, task criteria, query construction, restoration, and replay checks.
\item \textbf{Appendix~\ref{app:readout-statistics}: Statistical Procedures} --- supplementary comparisons, paired bootstrap families, and paired binary success intervals.
\item \textbf{Appendix~\ref{app:complete-results}: Supplementary Results and Analyses} --- within-25 references, candidate availability, output rules, geometry, and qualitative pairs.
\item \textbf{Appendix~\ref{app:mechanism-details}: Mechanism Evidence} --- action exchanges, fixed-member aggregation, PushT coverage strata, behavior propagation, and TwoRoom extensions.
\item \textbf{Appendix~\ref{app:related-work}: Additional Related Work} --- task-relevant equivalence, action fidelity, and evaluation units.
\item \textbf{Appendix~\ref{app:additional-analyses}: Extended Diagnostics and Intervention Results} --- later planning calls (\ref{app:later-calls}), mechanism attribution (\ref{app:mechanism-contributions}), cross-model scoring (\ref{app:cross-system}), deployable interventions (\ref{app:deployable}), TwoRoom training seeds (\ref{app:tworoom-seeds}), Cube encoder retraining (\ref{app:cube-architecture}), and training-based repairs (\ref{app:training-repairs}).
\end{itemize}

\section{Task Definitions and Evaluation Details}
\label{app:evaluation-details}

\subsection{Models, inputs, and planning configuration}
\label{app:system-configuration}

We evaluate one fixed LeWM model per task; Table~\ref{tab:model-inputs} links to the corresponding public model and source dataset pages. Each model runs in evaluation mode with frozen parameters, float32 computation, and TF32 disabled. The planner scores the final predicted 192-dimensional representation by its squared Euclidean distance to the encoded goal.

\begin{table}[htbp]
\centering
\caption{Public LeWM models and source datasets. Model and dataset names link to their respective Hugging Face pages.}
\label{tab:model-inputs}
\begin{tabular}{lll}
\toprule
Task & Public model & Public dataset \\
\midrule
Reacher & \href{https://huggingface.co/quentinll/lewm-reacher}{LeWM Reacher} & \href{https://huggingface.co/datasets/quentinll/lewm-reacher}{Reacher trajectories} \\
TwoRoom & \href{https://huggingface.co/quentinll/lewm-tworooms}{LeWM TwoRoom} & \href{https://huggingface.co/datasets/quentinll/lewm-tworooms}{TwoRoom trajectories} \\
Cube & \href{https://huggingface.co/quentinll/lewm-cube}{LeWM Cube} & \href{https://huggingface.co/datasets/quentinll/lewm-cube}{Cube single-expert trajectories} \\
PushT & \href{https://huggingface.co/quentinll/lewm-pusht}{LeWM PushT} & \href{https://huggingface.co/datasets/quentinll/lewm-pusht}{PushT expert training trajectories} \\
\bottomrule
\end{tabular}
\end{table}

Each planning call observes one image, scaled to float32, ImageNet-normalized, and resized to \mbox{$224\times224$}; predicted representations provide context for later rollout steps. CEM draws 300 candidate sequences in each of 30 rounds and retains 30 elites per round; it uses batch size one and variance scale 1.0. Each sequence spans five model steps of five environment commands. The native output is the round-30 elite mean, with warm starts on later planning calls.

Two additional TwoRoom checkpoints with different weights are evaluated on the same 256 episodes as the base planning study. Their fixed-pool comparisons reuse the base model's recorded first-call physical candidates and realized endpoints, which each checkpoint encodes and scores separately. Each checkpoint runs its own closed-loop search.

Actions are standardized componentwise using source-dataset statistics, processed in five-command blocks, inverse-transformed in float32, and passed to the environment. TwoRoom then clips commands to $[-1,1]$; Cube retains its native target limits.

\subsection{Task success and action timing}

Reacher succeeds when every joint satisfies $|q_j-q_j^g|<0.05$ radians, using the original coordinate difference. TwoRoom requires agent--target Euclidean distance below 16 environment units. Cube requires block-0 position to be within 0.04\,m of the target in three dimensions, with no orientation criterion. PushT requires the joint four-dimensional vector of agent and block positions to lie within Euclidean distance 20 of its goal, and the block's shortest circular angle error to be below $\pi/9$. Main candidate ranking uses the success label at environment step 25; behavioral comparisons use success at any point within the reported window. Missing or invalid observations leave success undefined.

The 25-step window counts environment action steps. Five consecutive environment commands form one model input block, and the endpoint prediction spans five such model steps. Reacher repeats each environment action over two internal steps and can stop on success within that repeat. We match its native and fixed-time trajectories at the internal physical step of first success.

\subsection{Query construction and initial states}

We sample episodes without replacement, taking one start from each. Each start has the required state fields and is paired with a goal 25 steps later in the same episode; it lies outside that goal's success region. For each task, 150 training, 50 validation, and 150 test episodes form disjoint splits created for this analysis from source trajectories; the base comparison uses the test split.

For Cube, all 350 sampled source starts lie outside their query goals' success regions. The 450 test-split closed-loop branches (three per query) lack recorded step-zero task states, so this initial-success check covers source starts only.

\subsection{PushT observations and restoration}

For PushT, we restore the recorded agent position and velocity, block position, and block angle. The block's linear and angular velocities come from the seeded reset. Within each query, paired candidates and branches start from the same reconstructed state. The current environment renders the initial and subsequent observations; a separate environment with the same seed renders the goal image from its recorded state. These rendered images are the planner's visual inputs.

\subsection{Replay and paired-execution checks}

The base comparison contains 600 complete query pairs. Exact cost ties follow the recorded native elite order and candidate identities. Across formal queries, we checked that candidate identities and output commands matched the recorded runs, together with the controller context, action conversion, and post-search random state. Targeted trajectory replays matched native and fixed-time execution through the first native success, including Reacher's internal stopping step. A further check on one continued query per task reproduced closed-loop execution using the cached first output.

\section{Statistical Procedures}
\label{app:readout-statistics}

Queries are the units of reported averages, and source episodes are the bootstrap resampling units. We adjust intervals separately for the comparison families specified below.

\subsection{Supplementary comparisons}
\label{app:supplementary-comparisons}

For the supplementary success-within-25 analysis, we classify each success--failure pair as correctly ordered, tied, or reversed under realized scoring and then under predicted scoring. These realized-to-predicted comparisons give nine transition categories. Reversing the scoring direction swaps correct-to-reversed and reversed-to-correct transitions, as in Section~\ref{sec:realized-discrimination}. We compute each category's fraction over all success--failure pairs within a query, then average equally across queries. Latent distances use the same two-stage aggregation. The 25-step input-by-output interaction is the realized-minus-predicted success-rate change for the lowest-cost candidate minus the corresponding change for the top-30 mean (Appendix~\ref{app:output-rule-comparison}). Transition, geometry, membership, timing, and interaction analyses were developed after inspecting the initial results and are exploratory.

\subsection{Paired bootstrap and comparison families}

We compute ranking effects within queries and form percentile intervals from 20,000 source-episode bootstrap resamples, keeping paired conditions together. Exact ties are evaluated at stored precision. Nominal 95\% intervals use the 2.5th and 97.5th percentiles. For a Bonferroni family of $m$ comparisons, the adjusted interval uses quantiles $0.05/(2m)$ and $1-0.05/(2m)$.

Three bootstrap families each contain one contrast per task ($m=4$): realized-minus-predicted concordance at fixed step 25 (Table~\ref{tab:native-rankings}), realized success-or-timeout concordance minus 0.5 (Table~\ref{tab:outcome-references}), and the 25-step input-by-output interaction (Appendix~\ref{app:output-rule-comparison}). Each family therefore uses 98.75\% adjusted intervals. The 50-step paired success comparison in Table~\ref{tab:closed-loop-outcomes} uses the binary interval construction below.

\subsection{Paired binary success intervals}
\label{app:paired-binary-intervals}

For two conditions, let $n_{ab}$ count queries with success $a$ under the first and $b$ under the second, where $a,b\in\{0,1\}$. With $n=n_{00}+n_{01}+n_{10}+n_{11}$ complete pairs, the second-minus-first success-rate difference is
\begin{equation}
\widehat\Delta=\frac{n_{01}-n_{10}}{n}.
\end{equation}
The denominator includes both-success and both-failure queries. A query with a missing outcome in either condition is recorded as an incomplete pair and excluded from this complete-pair estimate.

For a difference interval with target error rate $\alpha$, we construct a two-sided Clopper--Pearson interval for each discordance probability $p_{01}$ and $p_{10}$, each using error rate $\alpha/2$ and the full denominator $n$. If their bounds are $[L_{01},U_{01}]$ and $[L_{10},U_{10}]$, the conservative difference interval is
\begin{equation}
[L_{01}-U_{10},\ U_{01}-L_{10}].
\end{equation}
This interval retains sampling uncertainty even when all paired outcomes agree. An interval spanning zero is compatible with gains, losses, and zero net change. Nominal intervals use $\alpha=0.05$; Bonferroni-adjusted intervals use $\alpha=0.05/m$ for the following families.

The four-task 50-step comparison in Table~\ref{tab:closed-loop-outcomes} has $m=4$. For the mechanism interventions in Table~\ref{tab:mechanism-success}, Reacher's two velocity contrasts retain the original four-comparison adjustment. The four TwoRoom contrasts, four PushT complete-pool contrasts, and four PushT partial-pool contrasts each form a separate $m=4$ family. Cube's positive and negative shifts form an $m=2$ family and use 20,000 paired episode-bootstrap resamples clustered by source episode.

The TwoRoom planning study (Table~\ref{tab:tworoom-planning}) groups four simple input/output effects at two horizons, 25 and 50 steps, into an $m=8$ family. Its two horizon-specific interactions form a separate $m=2$ family evaluated with paired episode bootstrap. These interactions and Cube's signed-shift contrasts use exploratory bootstrap intervals; the other original success contrasts use the conservative paired-binary construction.

For the output-rule comparisons in Table~\ref{tab:tworoom-extensions}, argmin and mean-as-candidate span two model-input settings and two horizons ($m=8$); weighted elites span the same inputs and horizons ($m=4$). The six frozen-CEM configurations at two horizons form a separate $m=12$ family.

The checkpoint comparison uses another $m=12$ family: two checkpoints, three changes from each checkpoint's raw-input/native-output baseline (canonical input, canonical output, or both), and two horizons. Table~\ref{tab:tworoom-variants} shows the four canonical-input/native-output contrasts from this full family, retaining the 12-comparison adjustment.
\FloatBarrier

\section{Supplementary Results and Analyses}
\label{app:complete-results}

Table~\ref{tab:outcome-references} reports concordance with success within 25 steps, using realized representations at first success or timeout. The transition and geometry analyses below use the same within-window success definition with representations evaluated at fixed step 25. Moving from realized to predicted scoring, correct-to-reversed transitions exceed reversed-to-correct transitions in every task: 27.04\% versus 4.54\% in Reacher, 19.25\% versus 12.58\% in TwoRoom, 37.54\% versus 7.56\% in Cube, and 29.74\% versus 5.42\% in PushT. These fractions average equally across mixed-outcome queries, with ties recorded as separate transition categories (Appendix~\ref{app:supplementary-comparisons}).

\input{tables/outcome_references}

\subsection{Candidate Availability and Scoring-Based Selection}
\label{app:candidate-availability}

Within the native 25-step execution window, at least one of 300 candidates succeeds in 149/150 Reacher, 120/150 TwoRoom, 103/150 Cube, and 145/150 PushT queries. Among these pools with successful candidates, the lowest predicted-cost candidate fails in 93/149 Reacher and 35/103 Cube queries; realized scoring reduces these counts to 0/149 and 7/103. Replacing predicted with realized costs increases successful top-30 membership in 131 Reacher and 77 PushT queries, while decreasing it in nine and ten, respectively. These results locate selection errors within pools that contain successful candidates and show that rescoring can increase or decrease successful elite membership.

\subsection{Scoring Inputs and Output Rules}
\label{app:output-rule-comparison}

On 150 paired queries per task, we cross predicted or realized endpoint scoring with the lowest-cost candidate or top-30 mean, using the same final pool and success within 25 execution steps (Table~\ref{tab:selection-outcomes}). Realized scoring uses encoded fixed-25 execution outcomes as a diagnostic reference. Its success gain is larger for the lowest-cost candidate than for the mean in all four tasks.

The exploratory paired-query interaction measures this difference in gains (Appendix~\ref{app:supplementary-comparisons}). Estimates and 98.75\% intervals adjusted across the four tasks are, in percentage points: Reacher $+6.67\;[-1.33,15.33]$, TwoRoom $+5.33\;[0.67,10.67]$, Cube $+8.67\;[1.33,16.67]$, and PushT $+6.67\;[-0.67,14.00]$. The intervals are above zero for TwoRoom and Cube and span zero for Reacher and PushT. Thus, TwoRoom and Cube provide adjusted support for a smaller scoring-input benefit after elite averaging in this 150-query comparison.

\input{tables/selection_outcomes}

\paragraph{Continuation under native replanning.} Table~\ref{tab:closed-loop-outcomes} follows the first-call scoring intervention through a total budget of 50 environment steps. The diagnostic branch scores the first final candidate pool using realized fixed-25 endpoint representations and executes the top-30 mean. Both branches then continue with native control after the first 25-step segment when needed. This comparison uses future execution outcomes for the initial scoring intervention and measures success after subsequent native replanning.

\begin{table}[!htbp]
\centering
\input{tables/closed_loop_outcomes}
\end{table}
\FloatBarrier

\subsection{Outcome Separation and Local Ranking Errors}
\label{sec:prediction-geometry}

For each successful--failed candidate pair, we compute the squared L2 distance between its two realized representations and between its two predicted representations at step 25. Success is defined within the native 25-step window. We average within queries and then equally across queries supporting the relevant group. In Reacher, the mean squared distance increases from 79.65 under realized representations to 83.03 under predicted representations while concordance decreases. In Cube, this distance contracts for 95.04\% of pairs that change from correctly ordered to reversed and 94.72\% of pairs that remain correctly ordered. The two Cube groups thus have similar contraction frequencies despite different ranking outcomes.

\subsection{Local ranking examples}
\label{app:qualitative-examples}

For Reacher and Cube, we show the first eligible correct-to-reversed pair in query and candidate identity order. Physical errors below come from native success-or-timeout events; scores use representations from independent fixed-25 replays.

In Reacher, one candidate succeeds at step 24 with maximum joint error 0.0277 radians, while the other fails at step 25 with error 0.2044 radians. Their realized costs are 16.99 and 56.94, respectively, favoring the successful candidate; predicted costs are 63.73 and 28.85, favoring the failed candidate.

In Cube, the successful and failed candidates terminate at steps 17 and 25 with block errors 3.93 and 5.07\,cm. Their realized costs are 130.85 and 269.96, while predicted costs are 113.16 and 82.91. The successful-minus-failed cost margin therefore changes from $-139.12$ to $+30.25$. Both the Reacher and Cube pairs lie outside the selected top 30, and both queries have successful outputs.

\FloatBarrier

\section{Mechanism Evidence}
\label{app:mechanism-details}

\subsection{Action-component exchanges and execution equivalence}
\label{app:action-exchanges}

Each Cube block contains five normalized five-dimensional commands. The first action layer is a rank-10 $10\times25$ matrix with nullity 15; float64 SVD defines orthogonal row- and null-space projectors. We exchange null-space components between the two lowest-cost candidates, inverse-transform in float32, and execute with native target limits and no added clipping. Complementary exchanges change retained components instead.

Across 128 confirmation episodes, null-space exchanges change the first-layer response by at most $9.54\times10^{-7}$, a predicted coordinate by $2.38\times10^{-6}$, and cost by $4.58\times10^{-5}$; retained-component responses reach 2.54. Maximum block-position separation averages 4.47\,cm (95\% bootstrap interval 3.42--5.60\,cm), retaining 12 exact zeros and three machine-precision effects. The original 32 and additional 128 episodes do not overlap.

A separate control compares equal-norm null-space and retained-component displacements around feasible action centers, with commands inside the action bounds over the tested window. All 14 null-space directions produce physical differences, including 10 before any recorded native-limit activation. Two directions change success within the first five steps, one gain and one loss, with neither paired branch activating native limits during execution. For all eight directions tested with a 25-step budget, both the reference and perturbed commands succeeded within the window.

\subsection{Fixed-member aggregation interventions}
\label{app:aggregation-details}

Figure~\ref{fig:behavior-transfer} illustrates a fixed-member TwoRoom trajectory change and the three behavioral paths.

\input{figures/behavior_transfer}

For Cube, a native elite supplies a common projected displacement added to or subtracted from every elite; a rescaled row-space displacement is the control. Native selection and float32 averaging are unchanged. All 256 signed null-space conditions preserve elite identities and order. Of these comparisons, 232 have nonzero trajectory differences, including machine-scale differences. Paired success counts appear in Table~\ref{tab:mechanism-success}.

For TwoRoom, fixed-member conditions retain the original top-30 identities and order while removing all or half of each command's excess magnitude before float32 averaging. Individual executed commands remain unchanged after inverse transformation and clipping, but the mean can change. The expanded 512-episode test is separate from rescoring and uses paired initial states with native early termination.

\subsection{Samples and scoring mechanisms}

Mechanism groups use additional episodes from the same task datasets and checkpoints as the base 150-query comparisons. Episode lists for Cube, Reacher, TwoRoom, and PushT were frozen before outcomes were collected and exclude previously exposed source episodes. Reacher uses two fixed candidates per episode, TwoRoom averages squared prediction error across all 300 candidates, and Cube keeps its paired exchanges within each bootstrap unit.

The equal-magnitude TwoRoom control rotates the replacement-induced predicted endpoint change by 90 degrees in adjacent coordinate pairs. Command replacement lowers mean squared prediction error in all 16 initial episodes, whereas the rotated control increases it in all 16.

\subsection{TwoRoom cost-margin examples}

In the expanded TwoRoom group, 354 episodes contain both successful and failed candidates at step 25. Their equally weighted misranking change is $-3.72$ percentage points (95\% bootstrap interval $[-6.03,-1.46]$); the other 158 episodes lack such pairs.

We illustrate both directions with two pairs from the initial 16 episodes (zero-based IDs): candidates 1 and 186 in query 1 (the first worsening pool) and candidates 8 and 153 in query 0 (the first improving pool). In the worsening example, the successful-minus-failed cost margin changes from $-23.06$ to $13.23$ even though both candidates' squared prediction errors decrease. In the improving example, the margin changes from $20.78$ to $-237.99$. The worsening example shows that lower prediction error for both candidates can accompany an incorrect preference.

\Needspace{5\baselineskip}
\subsection{Expanded PushT coverage and scoring effects}
\label{app:pusht-coverage}

We retain static orientation references that pass contact and bounds checks.

\input{tables/pusht_cross_terms}

\input{tables/pusht_strata}

The 2,048 frozen episodes contain 396 complete, 1,393 partial, 69 all-legal-zero-angle, and 190 unavailable pools (Table~\ref{tab:pusht-strata}). Complete-pool scoring effects appear in Table~\ref{tab:pusht-cross-terms}. Removing $A$ from realized costs changes mean misranking by $-1.94$ percentage points (95\% interval $[-2.39,-1.52]$). In all-zero-angle pools, $A=0$ and removing $B$ changes mean misranking by $-15.17$ points ($[-17.37,-12.82]$; 64 improve, five worsen). In partial pools, removing $B$ changes it by $-2.11$ points ($[-2.75,-1.45]$; 707 improve, 667 worsen, 19 unchanged). This intervention modifies eligible candidates and retains native scores for the remaining candidates. Results are reported separately for each reference-coverage group. Intervals use 10,000 paired episode-bootstrap resamples and are nominal descriptive intervals.

\subsection{Behavior propagation}
\label{app:selection-responses}
\label{app:mechanism-success}

In TwoRoom, rescoring with canonicalized model inputs or the rotated-delta control changes elite membership and mean output in all 512 episodes. Fixed-member command replacements instead preserve membership and order by construction. In PushT complete pools, removing $B$, removing $A+B$, or doubling $A+B$ changes both in every pool; removing $A$ changes membership in 386 and the mean in 387. Table~\ref{tab:mechanism-success} reports paired success within 25 steps under native early termination. Reacher changes velocity under a fixed output; TwoRoom separates rescoring from fixed-member replacement; PushT remains an oracle diagnostic using realized endpoints and edited references.

\input{tables/mechanism_success}

\label{app:cube-support}
In PushT, removing $B$ yields nine gains and no losses in all-zero-angle pools, and 48 gains and 35 losses in partial pools with an interval crossing zero. Unavailable pools retain native outputs.

Pairwise candidate-component exchanges in Cube yield 15 gains and 16 losses across 320 null-space comparisons from the combined 160 episodes. Table~\ref{tab:mechanism-success} reports the separate fixed-member mean-output shifts on 128 episodes. All denominators retain cases with zero response or native-limit activation.

\subsection{Planning interfaces, output rules, and weight variants}
\label{app:planning-extensions}

The TwoRoom planning study crosses raw or canonical model inputs with native or canonicalized output commands over 256 paired episodes (Table~\ref{tab:tworoom-planning}). Its two input-by-output interactions are $0.00$ percentage points with adjusted interval $[-1.17,1.17]$ at step 25 and $+1.17$ points with $[-1.17,3.91]$ at step 50; all adjusted simple-effect and interaction intervals cross zero.

\input{tables/tworoom_planning}

The output-rule study compares three alternatives. Argmin executes the minimum-cost sequence from the final 300-candidate pool. Mean-as-candidate scores the native top-$K$ mean as one additional candidate and retains the mean on an exact tie.

Weighted elites average the final top-$K$ sequences with weights proportional to $\exp[-(c-\min c)/\max(\operatorname{sd}(c),\epsilon)]$, normalized to sum to one. The minimum and standard deviation are computed over these elite costs, and $\epsilon$ is float64 machine epsilon. Frozen-CEM rows vary $N$, $K$, or the number of rounds from the native $N=300$, $K=30$, 30-round setting; rows that change both $N$ and $K$ are joint configurations. All conditions are paired against the raw-input native-mean baseline with 187/256 successes by step 25 and 216/256 by step 50 (Table~\ref{tab:tworoom-extensions}).

\input{tables/tworoom_extensions}

The $N=300,K=60$ configuration worsens success at both horizons after adjustment; no tested alternative has an adjusted positive effect at both horizons. The checkpoint audit reuses the base TwoRoom model's native/native first-call final 300-candidate pools from the same 256 episodes. The identical physical command pools and realized endpoints are encoded and scored separately by the two additional checkpoints, so latent quantities are compared only within checkpoint. Both improve fixed-pool concordance under canonical input, while their separately generated canonical-input closed-loop differences are nonpositive and all adjusted intervals cross zero (Table~\ref{tab:tworoom-variants}).

Checkpoints A and B share the public model's architecture but were trained by us with a different setup from the public model. We use them as two weight variants for a limited checkpoint comparison; Appendix~\ref{app:tworoom-seeds} reports models retrained from scratch with different seeds.

\input{tables/tworoom_variants}
\FloatBarrier

\input{related_work_details}

\input{appendix_additional}

\end{document}

%% file: figures/study_design/study_design.tex
\begin{figure}[!t]
\centering
\includegraphics[width=\linewidth]{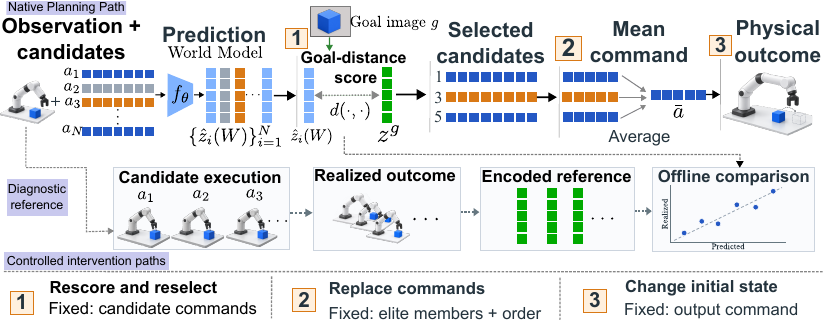}
\caption{Study design (schematic). The dashed branch executes the same candidates and encodes realized outcomes for offline comparison, outside native planning. Numbers mark intervention sites: (1) rescore and reselect fixed candidate commands; (2) replace commands before averaging with elite membership and order fixed; (3) change initial physical state with output commands fixed. Candidate and mean-output executions are measured separately.}
\label{fig:study-design}
\end{figure}

%% file: tables/native_rankings.tex
\begin{table}[!tb]
\centering
\caption{Concordance with step-25 success for fixed candidates and labels, scored from realized or predicted endpoint representations (Section~\ref{sec:decision-metrics}). $n$: mixed-outcome queries among 150 per task. Realized-minus-predicted intervals: 98.75\% family-adjusted.}
\label{tab:native-rankings}
\begin{tabular*}{\linewidth}{@{\extracolsep{\fill}}l r r r r c@{}}
\toprule
Task & $n$ & \shortstack{Realized\\endpoint} & \shortstack{Predicted\\endpoint} & \shortstack{Realized $-$\\predicted} & Adjusted interval \\
\midrule
Reacher & 148 & 0.9976 & 0.6596 & $+0.3379$ & $[0.2906,0.3889]$ \\
TwoRoom & 108 & 0.7852 & 0.7197 & $+0.0656$ & $[0.0086,0.1240]$ \\
Cube & 95 & 0.9045 & 0.5424 & $+0.3621$ & $[0.3044,0.4117]$ \\
PushT & 144 & 0.9045 & 0.6451 & $+0.2594$ & $[0.2040,0.3183]$ \\
\bottomrule
\end{tabular*}
\vspace{8pt}
\end{table}

%% file: figures/mechanism_atlas.tex
\begin{figure}[!t]
\centering
\includegraphics[width=0.90\linewidth]{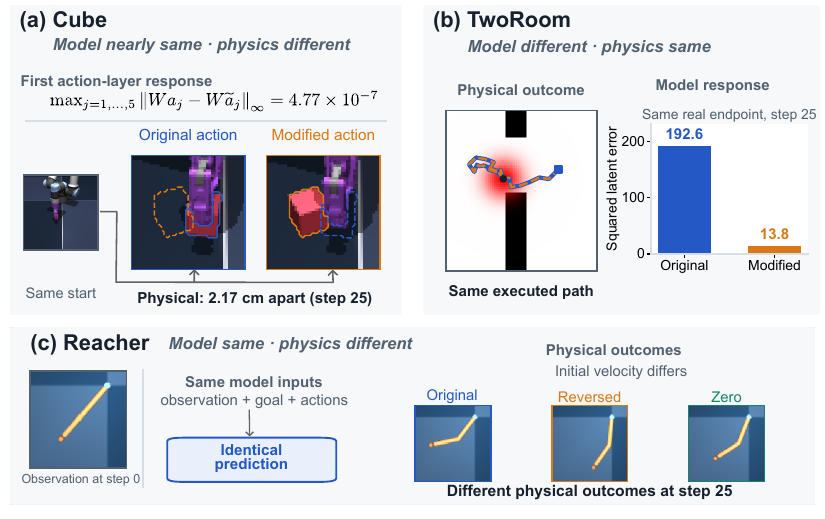}
\caption{Model responses and physical outcomes. (a) Cube: null-space exchanges preserve retained action components and barely change first-layer responses, but same-start executions leave block positions 2.17\,cm apart at step 25; contours mark current and other conditions. (b) TwoRoom: removing command excess preserves the executed path but changes prediction; bars compare squared errors at the same realized endpoint. (c) Reacher: identical observation, goal, and actions give the same prediction but different step-25 outcomes under original, reversed, or zero initial velocity.}
\label{fig:mechanism-atlas}
\end{figure}

%% file: figures/mechanism_support.tex
\begin{figure}[!t]
\centering
\includegraphics[height=4.2in]{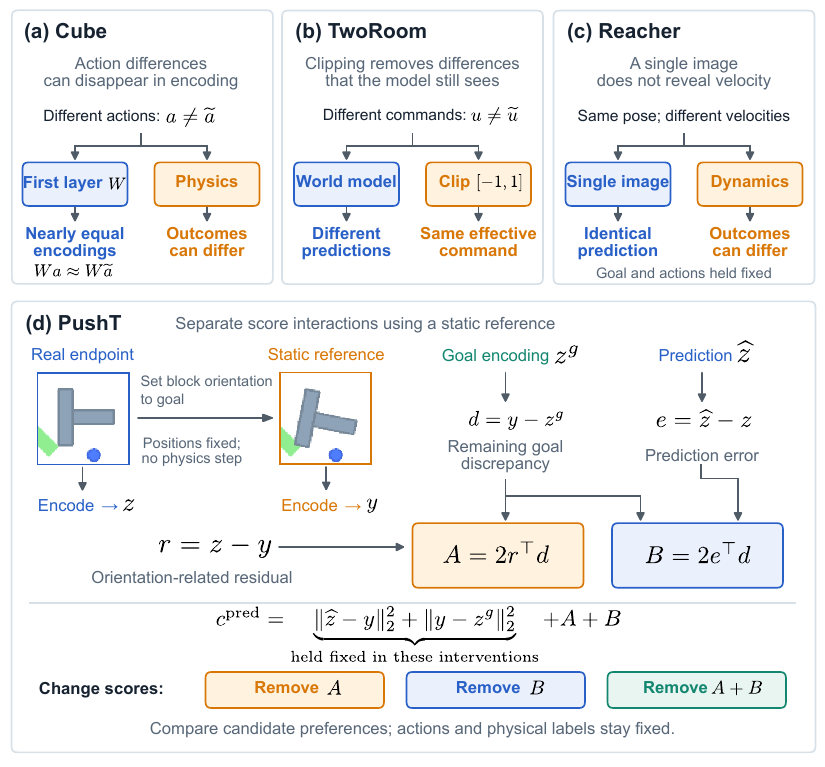}
\caption{Physical distinctions and score interactions. (a) Cube nearly ignores motion-changing actions; (b) TwoRoom distinguishes execution-equivalent commands; (c) Reacher's single image hides velocity. (d) PushT encodes a static orientation edit as $y$; with realized $z$, predicted $\hat z$, and goal $z^g$, $r=z-y$, $e=\hat z-z$, and $d=y-z^g$ give $A=2r^\top d$ and $B=2e^\top d$. Removing $A$, $B$, or both alters only scores; squared terms remain fixed (Table~\ref{tab:mechanism-evidence}).}
\label{fig:mechanism-support}
\end{figure}

%% file: tables/mechanism_evidence.tex
\begin{table}[!htb]
\centering
\small
\renewcommand{\arraystretch}{1.12}
\caption{Evidence for the mechanisms in Figure~\ref{fig:mechanism-support}. $n$ counts episodes. Brackets give nominal 95\% episode-bootstrap intervals. Negative changes in prediction error or misranking rate indicate improvement; ``pp'' denotes percentage points. Controls and full statistics: Appendix~\ref{app:mechanism-details}.}
\label{tab:mechanism-evidence}
\setlength{\tabcolsep}{3pt}
\begin{tabular}{@{}L{1.15in}r L{1.90in}L{1.75in}@{}}
\toprule
What is tested & $n$ & Observed effect & Measurement / variation \\
\midrule
\rowcolor{tblgroup}\multicolumn{4}{@{}p{\linewidth}@{}}{\textbf{Cube:} \textit{null-space exchanges}} \\
Model sensitivity & 128 & Max.\ $9.54\times10^{-7}$ / $2.38\times10^{-6}$ & First layer / predicted coordinates \\
Physical consequence & 128 & Mean 4.47\,cm $[3.42,5.60]$ & 12 zero; 3 nonzero $\leq 10^{-12}$\,m \\
\rowcolor{tblgroup}\multicolumn{4}{@{}p{\linewidth}@{}}{\textbf{TwoRoom:} \textit{remove excess command magnitude, step 25}} \\
Prediction error & 512 & Lower / higher / equal: 505 / 7 / 0 & Episode-averaged squared error \\
Misranking rate & 354 & $-3.72$ pp $[-6.03,-1.46]$ & Better / worse / unch.: 224 / 127 / 3 \\
\rowcolor{tblgroup}\multicolumn{4}{@{}p{\linewidth}@{}}{\textbf{Reacher:} \textit{zero vs.\ original velocity, squared error at step 5}} \\
Squared error & 512 & $-11.50$ $[-12.68,-10.33]$ & Two fixed candidates per episode \\
Closer to zero velocity & 512 & Both candidates: 484 / 512 & Compared with original velocity \\
\rowcolor{tblgroup}\multicolumn{4}{@{}p{\linewidth}@{}}{\textbf{PushT:} \textit{misranking change, 396 complete pools out of 2,048}} \\
Remove $A$ & 396 & $-2.62$ pp $[-4.59,-0.66]$ & Better / worse / unch.: 232 / 161 / 3 \\
Remove $B$ & 396 & $-14.60$ pp $[-16.16,-13.00]$ & Better / worse / unch.: 323 / 73 / 0 \\
Remove $A+B$ & 396 & $-19.15$ pp $[-20.49,-17.75]$ & Better / worse / unch.: 363 / 32 / 1 \\
\bottomrule
\end{tabular}
\par\smallskip
\parbox{\linewidth}{\footnotesize Cube responses are maximum absolute coordinate changes; physical separation is maximized over both exchanges and shared times. Only the TwoRoom misranking row excludes the 158 single-outcome pools. Retained-component controls: Appendix~\ref{app:action-exchanges}; other PushT coverage groups: Appendix~\ref{app:pusht-coverage}.}
\end{table}

%% file: tables/behavior_summary.tex
\begin{table}[!htb]
\centering
\footnotesize
\setlength{\abovecaptionskip}{2pt}
\renewcommand{\arraystretch}{1.12}
\caption{Paired success within 25 steps (native early termination). Family-adjusted paired-binary intervals; Cube uses episode bootstrap. We rescore all candidates in complete PushT pools and only eligible candidates in partial pools.}
\label{tab:behavior-summary}
\setlength{\tabcolsep}{3pt}
\begin{tabular*}{\linewidth}{@{\extracolsep{\fill}}l r c c@{}}
\toprule
Task / intervention & $n$ & Gains / losses & $\Delta$ [adjusted interval] (pp) \\
\midrule
\rowcolor{tblgroup}\multicolumn{4}{@{}p{\linewidth}@{}}{\textit{Rescore and reselect; average original commands}} \\
TwoRoom: remove excess & 512 & 20 / 4 & $+3.12\ [-0.61,6.75]$ \\
PushT complete: remove $A$ & 396 & 6 / 9 & $-0.76\ [-4.82,3.34]$ \\
PushT complete: remove $B$ & 396 & 23 / 1 & $+5.56\ [1.08,9.78]$ \\
PushT complete: remove $A+B$ & 396 & 23 / 2 & $+5.30\ [0.61,9.76]$ \\
PushT partial: remove $B$ & 1,393 & 48 / 35 & $+0.93\ [-1.64,3.49]$ \\
\rowcolor{tblgroup}\multicolumn{4}{@{}p{\linewidth}@{}}{\textit{Replace commands with elite membership and order fixed}} \\
TwoRoom: remove excess & 512 & 3 / 5 & $-0.39\ [-2.81,2.06]$ \\
Cube: positive null-space shift & 128 & 7 / 10 & $-2.34\ [-9.38,4.69]$ \\
Cube: negative null-space shift & 128 & 5 / 6 & $-0.78\ [-6.25,4.69]$ \\
\rowcolor{tblgroup}\multicolumn{4}{@{}p{\linewidth}@{}}{\textit{Change initial state with output fixed}} \\
Reacher: reverse velocity & 512 & 96 / 128 & $-6.25\ [-16.29,3.93]$ \\
Reacher: zero velocity & 512 & 216 / 21 & $+38.09\ [29.12,46.22]$ \\
\bottomrule
\end{tabular*}
\end{table}

%% file: tables/outcome_references.tex
\begin{table}[!htbp]
\centering
\caption{Concordance for the supplementary success-within-25 analysis. Realized scoring uses the observation at first success or timeout. $n$ counts equally weighted mixed-outcome queries out of 150; intervals are adjusted across four tasks (98.75\%).}
\label{tab:outcome-references}
\small
\begin{tabular*}{\linewidth}{@{\extracolsep{\fill}}l r r c@{}}
\toprule
Task & $n$ & Concordance $\uparrow$ & Adjusted interval for concordance $-0.5$ \\
\midrule
Reacher & 148 & 0.9977 & $[0.4972,0.4982]$ \\
TwoRoom & 89 & 0.5603 & $[-0.0225,0.1439]$ \\
Cube & 91 & 0.7918 & $[0.2092,0.3663]$ \\
PushT & 145 & 0.8906 & $[0.3627,0.4144]$ \\
\bottomrule
\end{tabular*}
\end{table}

%% file: tables/selection_outcomes.tex
\begin{table}[!htbp]
\centering
\caption{Success within the first 25 environment steps for four output conditions on the same final pool from the first planning call. Predicted and real inputs use the native distance to the goal at step 25. The real inputs are encoded fixed-duration replay observations. Argmin selects the lowest-cost candidate, whereas mean averages the top 30 action sequences and is executed separately. Each cell reports successes among 150 complete queries per task. Appendix~\ref{app:output-rule-comparison} reports the paired interaction estimates and adjusted intervals.}
\label{tab:selection-outcomes}
\normalsize
\renewcommand{\arraystretch}{1.12}
\begin{tabular*}{\linewidth}{@{\extracolsep{\fill}}l r r r r@{}}
\toprule
& \multicolumn{2}{c}{Predicted input} & \multicolumn{2}{c}{Real input} \\
\cmidrule(lr){2-3}\cmidrule(lr){4-5}
Task & Argmin $\uparrow$ & Mean $\uparrow$ & Argmin $\uparrow$ & Mean $\uparrow$ \\
\midrule
Reacher & 56 & 56 & 149 & 139 \\
TwoRoom & 101 & 105 & 116 & 112 \\
Cube & 68 & 69 & 96 & 84 \\
PushT & 99 & 104 & 142 & 137 \\
\bottomrule
\end{tabular*}
\end{table}

%% file: tables/closed_loop_outcomes.tex
\caption{Paired success within a total budget of 50 environment steps. The real-input branch substitutes realized fixed-25 endpoint representations for predicted endpoints when scoring the final candidate pool of the first planning call. Both branches use the native distance and top-30 mean, followed by native control after the first 25-step segment if needed. The real-input branch uses future execution outcomes as a diagnostic intervention. All 150 query pairs per task are complete. $\Delta$ is real-input minus native success rate in percentage points (pp). Paired binary intervals are nominal 95\% and Bonferroni-adjusted 98.75\% for the four-task comparison family.}
\label{tab:closed-loop-outcomes}
\small
\setlength{\tabcolsep}{4pt}
\begin{tabular}{l r r r c c}
\toprule
Task & Native & Real-input & $\Delta$ (pp) & 95\% CI & Adjusted CI \\
\midrule
Reacher & 127/150 & 150/150 & $+15.33$ & $[6.47, 23.11]$ & $[4.53, 24.91]$ \\
TwoRoom & 121/150 & 122/150 & $+0.67$ & $[-4.99, 6.24]$ & $[-6.21, 7.46]$ \\
Cube & 72/150 & 85/150 & $+8.67$ & $[-0.07, 16.74]$ & $[-1.93, 18.44]$ \\
PushT & 127/150 & 141/150 & $+9.33$ & $[1.87, 16.05]$ & $[0.26, 17.66]$ \\
\bottomrule
\end{tabular}

%% file: figures/behavior_transfer.tex
\begin{figure}[!t]
\centering
\includegraphics[width=\linewidth]{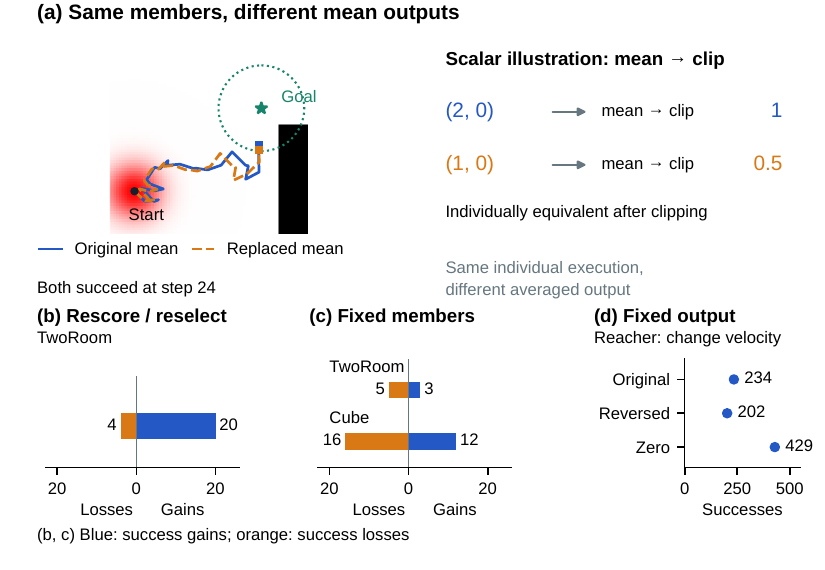}
\caption{Three paths to behavior. (a) Fixed-member TwoRoom mean outputs follow different paths but both succeed at step 24; this initial-study case is separate from the expanded samples. The schematic scalar commands illustrate clipping and averaging. (b,c) Paired success gains/losses: TwoRoom, 512 episodes per intervention; Cube, 256 signed comparisons from 128 episodes. (d) Reacher: success counts in 512 episodes under fixed outputs and altered initial velocities. Full paired counts appear in Table~\ref{tab:mechanism-success}.}
\label{fig:behavior-transfer}
\end{figure}

%% file: tables/pusht_cross_terms.tex
\begin{table}[!htbp]
\centering
\caption{PushT dominance misranking changes under predicted scoring, averaged over 396 complete pools from 2,048 new episodes. Negative changes indicate improvement. Intervals are nominal 95\% episode-bootstrap intervals; counts report episodes, not candidate pairs.}
\label{tab:pusht-cross-terms}
\begin{tabular*}{\linewidth}{@{\extracolsep{\fill}}l r c r@{}}
\toprule
Intervention & Change (pp) & 95\% interval & Better / worse / unchanged \\
\midrule
Remove $A$ & $-2.62$ & $[-4.59,-0.66]$ & 232 / 161 / 3 \\
Remove $B$ & $-14.60$ & $[-16.16,-13.00]$ & 323 / 73 / 0 \\
Remove $A+B$ & $-19.15$ & $[-20.49,-17.75]$ & 363 / 32 / 1 \\
Double $A+B$ & $+40.05$ & $[+38.40,+41.71]$ & 9 / 387 / 0 \\
\bottomrule
\end{tabular*}
\end{table}

%% file: tables/pusht_strata.tex
\begin{table}[!htbp]
\centering
\caption{PushT legal-reference coverage over 2,048 episodes. Candidate counts are within each 300-candidate pool; native success means success at any time within 25 steps under native early termination.}
\label{tab:pusht-strata}
\setlength{\tabcolsep}{4pt}
\begin{tabular*}{\linewidth}{@{\extracolsep{\fill}}l r r r r@{}}
\toprule
Group & Episodes & Eligible median & Nonzero-edit median & Native success \\
\midrule
Complete & 396 & 300 & 300 & 332 / 396 \\
Partial & 1,393 & 89 & 72 & 974 / 1,393 \\
All-legal zero-angle & 69 & 300 & 0 & 54 / 69 \\
Unavailable & 190 & 0 & 0 & 106 / 190 \\
\bottomrule
\end{tabular*}
\end{table}

%% file: tables/mechanism_success.tex
\begin{table}[!htb]
\centering
\caption{Paired task success under the expanded mechanism interventions. Gains and losses count changes in success, not trajectory. Intervals are family-adjusted conservative paired-binary intervals, except Cube's adjusted episode-bootstrap intervals across two signs. PushT complete rows intervene on every candidate; partial rows retain native scores for ineligible candidates.}
\label{tab:mechanism-success}
\setlength{\tabcolsep}{3pt}
\begin{tabular*}{\linewidth}{@{\extracolsep{\fill}}l r c c c@{}}
\toprule
Task / intervention & $n$ & Success: old $\to$ new & G / L & $\Delta$ [adj. interval] (pp) \\
\midrule
Reacher: reverse velocity & 512 & $234\to202$ & 96 / 128 & $-6.25\ [-16.29,3.93]$ \\
Reacher: zero velocity & 512 & $234\to429$ & 216 / 21 & $+38.09\ [29.12,46.22]$ \\
\midrule
TwoRoom: rescore excess & 512 & $356\to372$ & 20 / 4 & $+3.12\ [-0.61,6.75]$ \\
TwoRoom: rescore control & 512 & $356\to355$ & 6 / 7 & $-0.20\ [-3.18,2.80]$ \\
TwoRoom: fixed remove & 512 & $356\to354$ & 3 / 5 & $-0.39\ [-2.81,2.06]$ \\
TwoRoom: fixed halve & 512 & $356\to357$ & 1 / 0 & $+0.20\ [-1.12,1.54]$ \\
\midrule
PushT complete: remove $A$ & 396 & $332\to329$ & 6 / 9 & $-0.76\ [-4.82,3.34]$ \\
PushT complete: remove $B$ & 396 & $332\to354$ & 23 / 1 & $+5.56\ [1.08,9.78]$ \\
PushT complete: remove $A+B$ & 396 & $332\to353$ & 23 / 2 & $+5.30\ [0.61,9.76]$ \\
PushT complete: double $A+B$ & 396 & $332\to248$ & 5 / 89 & $-21.21\ [-28.45,-13.32]$ \\
\midrule
PushT partial: remove $A$ & 1,393 & $974\to979$ & 27 / 22 & $+0.36\ [-1.65,2.37]$ \\
PushT partial: remove $B$ & 1,393 & $974\to987$ & 48 / 35 & $+0.93\ [-1.64,3.49]$ \\
PushT partial: remove $A+B$ & 1,393 & $974\to992$ & 49 / 31 & $+1.29\ [-1.23,3.80]$ \\
PushT partial: double $A+B$ & 1,393 & $974\to705$ & 20 / 289 & $-19.31\ [-23.15,-15.31]$ \\
\midrule
Cube: positive null shift & 128 & $67\to64$ & 7 / 10 & $-2.34\ [-9.38,4.69]$ \\
Cube: negative null shift & 128 & $67\to66$ & 5 / 6 & $-0.78\ [-6.25,4.69]$ \\
\bottomrule
\end{tabular*}
\end{table}

%% file: tables/tworoom_planning.tex
\begin{table}[!htb]
\centering
\caption{TwoRoom input/output interventions throughout closed-loop replanning on 256 paired episodes. Raw/canonical denotes model input and native/canonical the output interface. Simple effects use family-adjusted paired-binary intervals (family size 8); interactions use paired episode-bootstrap intervals (family size 2).}
\label{tab:tworoom-planning}
\setlength{\tabcolsep}{4pt}
\begin{tabular*}{\linewidth}{@{\extracolsep{\fill}}l r r@{}}
\toprule
Input / output arm & Success by 25 & Success by 50 \\
\midrule
Raw / native & 187 / 256 & 216 / 256 \\
Canonical / native & 190 / 256 & 198 / 256 \\
Raw / canonical & 187 / 256 & 214 / 256 \\
Canonical / canonical & 190 / 256 & 199 / 256 \\
\midrule
Simple effect & $\Delta_{25}$ [adjusted interval] & $\Delta_{50}$ [adjusted interval] \\
\midrule
Input at native output & $+1.17\ [-9.49,11.77]$ & $-7.03\ [-15.48,1.84]$ \\
Input at canonical output & $+1.17\ [-9.49,11.77]$ & $-5.86\ [-14.64,3.27]$ \\
Output at raw input & $0.00\ [-3.36,3.36]$ & $-0.78\ [-5.41,3.92]$ \\
Output at canonical input & $0.00\ [-2.49,2.49]$ & $+0.39\ [-3.34,4.11]$ \\
Input $\times$ output interaction & $0.00\ [-1.17,1.17]$ & $+1.17\ [-1.17,3.91]$ \\
\bottomrule
\end{tabular*}
\end{table}

%% file: tables/tworoom_extensions.tex
\begin{table}[!htb]
\centering
\renewcommand{\arraystretch}{1.08}
\caption{TwoRoom output-rule and frozen-CEM extensions on 256 episodes, all paired against the shared native/native baseline (187 successes by step 25; 216 by step 50). Cells give success (gains/losses) and percentage-point change with family-adjusted paired-binary intervals ($m=8$ for argmin and mean-as-candidate, $m=4$ for weighted elites, $m=12$ for frozen CEM). Only $N150/K15$ and $N600/K60$ change both $N$ and $K$.}
\label{tab:tworoom-extensions}
\setlength{\tabcolsep}{3pt}
\begin{tabular*}{\linewidth}{@{\extracolsep{\fill}}l c c c c@{}}
\toprule
Condition & $S_{25}$ (G/L) & $\Delta_{25}$ [interval] & $S_{50}$ (G/L) & $\Delta_{50}$ [interval] \\
\midrule
\rowcolor{tblgroup}\multicolumn{5}{@{}p{\linewidth}@{}}{\textit{Output rules with raw model input}} \\
Argmin & 186 (4/5) & $-0.39\ [-5.86,5.11]$ & 212 (4/8) & $-1.56\ [-7.61,4.60]$ \\
Mean as candidate & 186 (4/5) & $-0.39\ [-5.86,5.11]$ & 213 (4/7) & $-1.17\ [-7.04,4.79]$ \\
Weighted elites & 187 (0/0) & $0.00\ [-2.23,2.23]$ & 213 (1/4) & $-1.17\ [-5.08,2.84]$ \\
\rowcolor{tblgroup}\multicolumn{5}{@{}p{\linewidth}@{}}{\textit{Output rules with canonical model input}} \\
Argmin & 192 (23/18) & $+1.95\ [-8.50,12.30]$ & 199 (6/23) & $-6.64\ [-15.00,2.12]$ \\
Mean as candidate & 192 (23/18) & $+1.95\ [-8.50,12.30]$ & 198 (6/24) & $-7.03\ [-15.48,1.84]$ \\
Weighted elites & 191 (23/19) & $+1.56\ [-8.24,11.29]$ & 201 (6/21) & $-5.86\ [-13.45,2.05]$ \\
\rowcolor{tblgroup}\multicolumn{5}{@{}p{\linewidth}@{}}{\textit{Frozen CEM configurations with raw model input}} \\
$N150/K15$ & 175 (15/27) & $-4.69\ [-15.38,6.28]$ & 210 (8/14) & $-2.34\ [-10.49,5.96]$ \\
$N300/K15$ & 192 (24/19) & $+1.95\ [-9.15,12.94]$ & 227 (16/5) & $+4.30\ [-3.71,12.01]$ \\
$N300/K60$ & 152 (9/44) & $-13.67\ [-24.49,-2.06]$ & 186 (4/34) & $-11.72\ [-20.78,-1.93]$ \\
$N600/K60$ & 204 (28/11) & $+6.64\ [-3.89,16.77]$ & 223 (12/5) & $+2.73\ [-4.66,9.93]$ \\
15 rounds & 198 (13/2) & $+4.30\ [-2.45,10.74]$ & 219 (6/3) & $+1.17\ [-4.54,6.79]$ \\
45 rounds & 189 (5/3) & $+0.78\ [-4.69,6.19]$ & 215 (5/6) & $-0.39\ [-6.58,5.82]$ \\
\bottomrule
\end{tabular*}
\end{table}

%% file: tables/tworoom_variants.tex
\begin{table}[!htb]
\centering
\caption{TwoRoom checkpoint extension for two additional checkpoints, A and B, sharing the public architecture with different weights. The fixed-pool comparison uses 164 mixed queries per checkpoint (by within-25 success). Closed-loop rows compare canonical model input with each checkpoint's native/native baseline over 256 episodes; parentheses give gains/losses and paired-binary intervals use a 12-contrast family.}
\label{tab:tworoom-variants}
\setlength{\tabcolsep}{4pt}
\small
\begin{tabular*}{\linewidth}{@{\extracolsep{\fill}}l c c@{}}
\toprule
Checkpoint & Raw $\to$ canonical concordance & Improved / worsened / unchanged \\
\midrule
A & $0.7385\to0.8438$ & 134 / 26 / 4 \\
B & $0.7472\to0.8421$ & 122 / 37 / 5 \\
\bottomrule
\end{tabular*}
\par\smallskip
\begin{tabular*}{\linewidth}{@{\extracolsep{\fill}}l c c@{}}
\toprule
Checkpoint / horizon & Native $\to$ canonical-input success (G/L) & $\Delta$ [adjusted interval] (pp) \\
\midrule
A / 25 & $204\to200$ (10/14) & $-1.56\ [-10.10,7.08]$ \\
A / 50 & $217\to208$ (6/15) & $-3.52\ [-11.35,4.56]$ \\
B / 25 & $180\to171$ (11/20) & $-3.52\ [-12.92,6.11]$ \\
B / 50 & $200\to183$ (4/21) & $-6.64\ [-14.63,1.79]$ \\
\bottomrule
\end{tabular*}
\end{table}

%% file: related_work_details.tex
\section{Additional Related Work}
\label{app:related-work}

\textbf{Task-relevant equivalence and hidden state.} DeepMDP learns representations through reward and next-latent-state prediction \citep{gelada2019deepmdp}, while bisimulation-based learning aligns latent distances with behavioral similarity \citep{zhang2021invariant}. These objectives connect representation similarity to task dynamics. Our Cube interventions test physically consequential action directions nearly ignored by the first action layer; TwoRoom tests prediction responses to command differences removed by execution-time clipping. Partial observability adds a different issue: Structured World Belief maintains multiple object-state hypotheses when observations are incomplete \citep{singh2021structured}. In Reacher, our velocity interventions expose differences hidden from a single image, motivating history or additional state input.

\textbf{Action fidelity and execution equivalence.} ActSWM trains latent rollouts to distinguish alternative-action futures \citep{gan2026actswm}. WorldSimProbe checks whether supplied actions induce corresponding robot motion and whether predicted environment interactions follow that motion \citep{co2026worldsimprobe}. Our comparisons separately test similarity of model responses, equivalence of candidate execution, and equivalence after elite averaging. Cube shows physical motion differences along directions nearly ignored by action encoding. TwoRoom shows the converse: commands with identical clipped execution produce different predictions, and averaging these commands can break their execution equivalence.

\textbf{Evaluation units.} ACT-Bench measures how faithfully generated driving videos follow supplied action trajectories \citep{arai2024actbench}. \citet{tseng2025policyevaluation} evaluate video world models through policy rankings and agreement between predicted and actual policy values. We evaluate preferences between candidates executed from the same initial state, using task success or physical dominance, then follow the selected elite mean into execution. Fixed-pool rescoring reevaluates candidate costs and permits reselection, fixed-member edits change output formation, and fixed-output tests change initial physical state. This separates candidate-ranking evidence from the behavior of the command the planner ultimately executes.

%% file: appendix_additional.tex
\providecommand{\twol}[2]{\begin{tabular}[t]{@{}c@{}}#1\\#2\end{tabular}}
\section{Extended Diagnostics and Intervention Results}
\label{app:additional-analyses}

This appendix gives the protocols and full results for the analyses summarized in Sections~\ref{sec:information-analysis}--\ref{sec:conclusion}. Appendices~\ref{app:later-calls}--\ref{app:cross-system} extend the fixed-pool audit to later planning calls, to the contribution of each mechanism, and to two other world models. Appendix~\ref{app:deployable} evaluates planner changes that use only information available at decision time, and Appendices~\ref{app:tworoom-seeds}--\ref{app:training-repairs} test retrained and fine-tuned models. Analyses that score candidates with their executed outcomes serve as diagnostics. Statistics follow Appendix~\ref{app:readout-statistics}: Table~\ref{tab:mechanism-planning} uses paired-binary intervals, Table~\ref{tab:cross-system-behavior} uses paired episode bootstrap, and multi-seed planner comparisons (Tables~\ref{tab:deployable}--\ref{tab:cube-architecture}) average per-query differences across planner seeds before episode-level bootstrap resampling. Adjusted intervals are Bonferroni-corrected within each set of planned comparisons.

\subsection{Later planning calls}
\label{app:later-calls}

Table~\ref{tab:native-rankings} compares predicted and realized scores on the first planning call. Here we ask whether the same gap appears when the planner replans. We let the native planner run for up to 100 steps, replanning every 25 steps, on the 150 test queries of each task and on 50 further TwoRoom and Cube queries drawn from other source episodes. Whenever an episode reaches a new planning call, we execute every candidate in that call's pool for 25 steps and score it with both its predicted and its realized endpoint, as in Table~\ref{tab:native-rankings}. Later calls occur only in episodes that are still unsolved. Intervals are adjusted for the twelve comparisons across later calls and tasks.

\begin{table}[!htb]
\centering
\footnotesize
\caption{Realized-minus-predicted concordance gap at each planning call. In parentheses: pools with both successful and failed candidates, and all pools reaching that call. First-call gaps are shown for reference. Brackets: intervals adjusted across the twelve later-call comparisons, shown when at least five episodes support the estimate.}
\label{tab:later-calls}
\vspace{3pt}
\setlength{\tabcolsep}{3pt}
\begin{tabular*}{\linewidth}{@{\extracolsep{\fill}}l c c c c@{}}
\toprule
Task (queries) & First call & Second call & Third call & Fourth call \\
 & gap (mixed) & gap [adj.] (mixed/pools) & gap [adj.] (mixed/pools) & gap [adj.] (mixed/pools) \\[2pt]
\midrule
Reacher (150) & \twol{0.338}{(148)} & \twol{0.217 [0.159, 0.283]}{(94/94)} & \twol{0.202 [0.105, 0.331]}{(23/23)} & \twol{0.119 [0.061, 0.197]}{(5/5)} \\
TwoRoom (200) & \twol{0.057}{(141)} & \twol{0.118 [$-$0.018, 0.277]}{(23/61)} & \twol{0.291 [0.036, 0.813]}{(5/39)} & \twol{0.102}{(2/33)} \\
Cube (200) & \twol{0.376}{(129)} & \twol{0.199 [$-$0.535, 0.568]}{(5/102)} & \twol{0.478}{(1/98)} & \twol{--}{(0/98)} \\
PushT (150) & \twol{0.259}{(144)} & \twol{0.248 [0.097, 0.403]}{(35/46)} & \twol{0.383 [0.064, 0.716]}{(13/23)} & \twol{0.618 [$-$0.036, 0.956]}{(5/16)} \\
\bottomrule
\end{tabular*}
\end{table}

Point estimates stay positive at every estimable later call (Table~\ref{tab:later-calls}), with adjusted intervals above zero in Reacher at the second to fourth calls, in PushT at the second and third, and in TwoRoom at the third. At the second call, 97/102 Cube pools and 35/61 TwoRoom pools had no successful candidate at step 25. By step 100, the native planner solves 149/150 Reacher, 169/200 TwoRoom, 102/200 Cube, and 135/150 PushT episodes. Because later calls occur only in unsolved episodes, changes across calls reflect both harder states and different candidates.

\subsection{How much the mechanisms explain}
\label{app:mechanism-contributions}

Section~\ref{sec:lewm-attribution} summarizes how much of the gap between predicted and realized scores each LeWM mechanism closes. For each candidate, we split the predicted cost $p$ into three parts: the realized cost $t$, a scalar term $\delta$ due to the task's designated mechanism, and the remaining prediction error. Removing $\delta$ gives a score $p-\delta$ with only the mechanism corrected, and $t+\delta$ gives a score with only the other errors corrected. Together with $p$ and $t$, this yields four scores for the same candidates, goals, and step-25 labels. The mechanism term $\delta$ is defined as follows.
\begin{itemize}
\item \textbf{Reacher (initial velocity):} the realized cost from the same state with zero joint velocity minus the realized cost from the original state ($t_{\mathrm{zero}}-t$). Both states produce the same image.
\item \textbf{Cube (null space):} the candidate's average realized cost after its null-space component $a_N$ is replaced by those of eight other candidates from the same pool, minus its original realized cost.
\item \textbf{TwoRoom (excess command):} the native predicted cost minus the predicted cost when commands are clipped before encoding ($p-p_{\mathrm{clip}}$), on the 512 episodes of Section~\ref{sec:prediction-preferences}.
\item \textbf{PushT (term $B$):} term $B$ of Equation~\ref{eq:physical-cross-terms} for candidates with a valid edited reference (and $0$ for ineligible candidates in partial pools), evaluated on complete pools and, as a secondary group, on partial pools.
\end{itemize}
The share of the gap closed by the mechanism compares the concordance gain from removing $\delta$ with the full realized-minus-predicted gap, $[C(p-\delta)-C(p)]/[C(t)-C(p)]$. Because this share depends on how $\delta$ is defined, it describes the fixed-pool ranking gap rather than dividing planning failures among causes. Intervals are adjusted across eight comparisons: four tasks, each with the mechanism corrected before and after the other errors.

\begin{table}[!htb]
\centering
\footnotesize
\caption{Four scores on the same candidate pools, evaluated on pools with both successful and failed candidates. A: concordance and the share of the realized-minus-predicted gap closed by correcting only the mechanism. B: the mechanism's effect on concordance before and after the other errors are corrected. Brackets: adjusted intervals.}
\label{tab:mechanism-ranking}
\setlength{\tabcolsep}{2pt}
\begin{tabular*}{\linewidth}{@{\extracolsep{\fill}}l r c c c c c@{}}
\toprule
\rowcolor{tblgroup}\multicolumn{7}{@{}p{\linewidth}@{}}{\textit{A. Concordance under four scores}} \\
Task (mechanism) & Mixed/pools & Predicted & \shortstack{Mechanism\\corrected} & \shortstack{Other errors\\corrected} & Realized & \shortstack{Gap closed by\\mechanism [adj.]} \\
\midrule
Reacher (velocity) & 148/150 & 0.660 & 0.923 & 0.728 & 0.998 & 78\% [71, 84] \\
Cube (null space) & 95/150 & 0.542 & 0.841 & 0.721 & 0.904 & 82\% [77, 87] \\
TwoRoom (excess command) & 354/512 & 0.741 & 0.778 & 0.756 & 0.796 & 67\% [20, 96] \\
PushT complete (term $B$) & 379/396 & 0.694 & 0.754 & 0.582 & 0.780 & 69\% [48, 87] \\
PushT partial (term $B$) & 1,306/1,393 & 0.672 & 0.707 & 0.763 & 0.917 & 14\% [9, 19] \\
\bottomrule
\end{tabular*}
\par\smallskip
\begin{tabular*}{\linewidth}{@{\extracolsep{\fill}}l c c c@{}}
\toprule
\rowcolor{tblgroup}\multicolumn{4}{@{}p{\linewidth}@{}}{\textit{B. Mechanism effect on concordance}} \\
Task & Before other corrections [adj.] & After other corrections [adj.] & Realized $-$ predicted gap [adj.] \\
\midrule
Reacher & $+0.263\ [0.207, 0.321]$ & $+0.269\ [0.217, 0.323]$ & $+0.338\ [0.286, 0.392]$ \\
Cube & $+0.298\ [0.238, 0.351]$ & $+0.184\ [0.144, 0.223]$ & $+0.362\ [0.298, 0.414]$ \\
TwoRoom & $+0.037\ [0.006, 0.069]$ & $+0.040\ [0.010, 0.070]$ & $+0.056\ [0.024, 0.089]$ \\
PushT complete & $+0.060\ [0.029, 0.092]$ & $+0.199\ [0.168, 0.231]$ & $+0.086\ [0.052, 0.120]$ \\
PushT partial & $+0.035\ [0.022, 0.048]$ & $+0.154\ [0.139, 0.169]$ & $+0.245\ [0.226, 0.264]$ \\
\bottomrule
\end{tabular*}
\end{table}

Correcting the mechanism alone closes most of the gap in each task (Table~\ref{tab:mechanism-ranking}); TwoRoom's interval is wide because its gap is small (0.056). The two corrections overlap. In Cube, correcting the other errors alone closes 49\% of the gap, and correcting the mechanism afterwards closes the remaining 51\%. In PushT, the other errors had offset term $B$ (Section~\ref{sec:physical-factor-scoring}), so correcting them alone lowers concordance from 0.694 to 0.582, after which $B$ has a larger effect. In partial PushT pools, where only some candidates can be corrected, the mechanism closes 14\% of a larger gap.

\paragraph{Planning.} Each score selects its own top-30 elites from the first-call pool, and their mean is executed; after 25 steps, the native planner takes over. For consistency across all four scores, each intervention applies to the first call only. TwoRoom's $p-\delta=p_{\mathrm{clip}}$ requires only commands and the model, whereas the remaining corrected scores use executed candidate outcomes and serve as diagnostics. Intervals are adjusted across eight comparisons at each horizon, so they differ from those in Tables~\ref{tab:behavior-summary} and~\ref{tab:mechanism-success}.

\begin{table}[!htb]
\centering
\footnotesize
\caption{First-call scoring followed by native replanning: successes within 25 and 50 steps, and the change in success (percentage points) from correcting the mechanism, relative to the predicted score or to the score with the other errors corrected. Brackets: adjusted intervals.}
\label{tab:mechanism-planning}
\setlength{\tabcolsep}{2.5pt}
\begin{tabular*}{\linewidth}{@{\extracolsep{\fill}}l r c c c c c c c@{}}
\toprule
 & & \multicolumn{4}{c}{Success, 25 / 50 steps} & \multicolumn{2}{c}{Mechanism vs.\ predicted} & Real.\ $-$ Other (pp) \\
\cmidrule(lr){3-6}\cmidrule(lr){7-8}\cmidrule(l){9-9}
Task & $n$ & Pred. & Mech. & Other & Real. & Within 25 & By 50 & By 50 \\[2pt]
\midrule
Reacher & 150 & 56 / 127 & 107 / 141 & 73 / 123 & 139 / 150 & \twol{$+34.0$}{$[15.5, 49.5]$} & \twol{$+9.3$}{$[-2.3, 20.0]$} & \twol{$+18.0$}{$[5.6, 28.8]$} \\[2pt]
Cube & 150 & 69 / 72 & 84 / 85 & 86 / 88 & 84 / 85 & \twol{$+10.0$}{$[-1.9, 20.9]$} & \twol{$+8.7$}{$[-4.1, 20.6]$} & \twol{$-2.0$}{$[-10.1, 6.4]$} \\[2pt]
TwoRoom & 512 & 356 / 408 & 372 / 405 & 360 / 410 & 370 / 408 & \twol{$+3.1$}{$[-0.9, 7.0]$} & \twol{$-0.6$}{$[-5.0, 3.9]$} & \twol{$-0.4$}{$[-4.6, 3.8]$} \\[2pt]
PushT & 396 & 332 / 363 & 354 / 369 & 303 / 350 & 362 / 378 & \twol{$+5.6$}{$[0.7, 10.1]$} & \twol{$+1.5$}{$[-2.7, 5.7]$} & \twol{$+7.1$}{$[1.8, 12.0]$} \\[2pt]
\bottomrule
\end{tabular*}
\end{table}

Correcting the mechanism raises early success in Reacher and PushT, and the gain shrinks once native replanning resumes (Table~\ref{tab:mechanism-planning}). In TwoRoom, the correction rescues 20 episodes within 25 steps and loses four; by step 50, the native planner also solves 13 of the 20, and the totals become 12 gains and 15 losses. In Cube, the mechanism-corrected score reaches the same 50-step success as realized scoring (85/150, against 72/150 natively).

In Cube, the mechanism also acts through the executed output. Replacing the null-space component of the native first output with that of a randomly drawn candidate keeps average 50-step success at 47.9\% over eight draws, against 48.0\% natively (72/150, as in Table~\ref{tab:closed-loop-outcomes}), yet 17 of the 78 native failures succeed in at least one draw. Appendix~\ref{app:deployable} shows that removing this component from every output raises success.

\subsection{Other world models}
\label{app:cross-system}

We repeated the first-call audit with DINO-WM \citep{zhou2025dinowm} and JEPA-WM \citep{terver2026jepawms} on PushT and on two tasks from their benchmarks: Wall, a 2-D navigation task, and Metaworld reach-wall, a robot-arm reaching task. Both models map actions at full rank. DINO-WM concatenates an action embedding with the visual features, and JEPA-WM conditions its predictor on actions through adaptive layer normalization. For DINO-WM, we use the reproduction weights released by \citet{terver2026jepawms}. Each model plans with its own CEM settings over a 30-step horizon and scores endpoints by visual and proprioceptive squared error.

As in Table~\ref{tab:native-rankings}, each query contributes the candidates of its first planning call. Every candidate is executed for 30 steps, labeled by the task's success criterion, and rescored with its executed endpoint. To see how prediction errors enter the score, we split the visual part of the predicted cost as in Equation~\ref{eq:prediction-cost-decomposition}: besides the realized cost, it contains a squared-error term Q, which grows with the size of the error $e$, and a directional term D, which is positive when $e$ points away from the goal and negative when it points toward it. We then remove Q or D from the predicted score and recompute concordance. PushT uses 150 queries from 21 source trajectories, and Wall and Metaworld use 96 and 48 initial states per model. In Wall and PushT, one plan covers the whole 30-step episode; in Metaworld, the planner executes 15 steps of each plan and replans within a 100-step budget.

\begin{table}[!htb]
\centering
\footnotesize
\caption{Other world models: concordance of predicted and realized scores on first-call pools, with adjusted intervals for the gap. Lower panel: concordance after replacing only the visual prediction with the executed endpoint, or after removing the directional term D or the squared-error term Q from the predicted score; $\Delta$ is the change from the predicted score, with nominal 95\% intervals.}
\label{tab:cross-system-ranking}
\setlength{\tabcolsep}{3pt}
\begin{tabular*}{\linewidth}{@{\extracolsep{\fill}}l l c c c c@{}}
\toprule
Task & Model & Mixed / all-succ. / all-fail. & Predicted & Realized & Gap [adj.] \\
\midrule
PushT & DINO-WM & 29 / 69 / 52 & 0.798 & 0.868 & $+0.070\ [-0.016, 0.145]$ \\
PushT & JEPA-WM & 13 / 86 / 51 & 0.679 & 0.951 & $+0.272\ [0.095, 0.455]$ \\
Wall & DINO-WM & 46 / 25 / 25 & 0.693 & 0.998 & $+0.306\ [0.233, 0.384]$ \\
Wall & JEPA-WM & 57 / 23 / 16 & 0.686 & 0.991 & $+0.305\ [0.238, 0.373]$ \\
Metaworld & DINO-WM & 1 / 0 / 47 & 0.502 & 0.494 & 1 mixed pool \\
Metaworld & JEPA-WM & 0 / 0 / 48 & -- & -- & -- \\
\bottomrule
\end{tabular*}
\par\smallskip
\setlength{\tabcolsep}{2pt}
\begin{tabular*}{\linewidth}{@{\extracolsep{\fill}}l l c c c c c@{}}
\toprule
Task & Model & \shortstack{Visual only\\realized} & Remove D & $\Delta$ [95\%] & Remove Q & $\Delta$ [95\%] \\
\midrule
PushT & DINO-WM & 0.868 & 0.770 & $-0.028\ [-0.131, 0.055]$ & 0.553 & $-0.245\ [-0.391, -0.066]$ \\
PushT & JEPA-WM & 0.951 & 0.917 & $+0.237\ [0.066, 0.406]$ & 0.413 & $-0.266\ [-0.450, -0.072]$ \\
Wall & DINO-WM & 0.998 & 0.977 & $+0.284\ [0.226, 0.346]$ & 0.191 & $-0.502\ [-0.570, -0.431]$ \\
Wall & JEPA-WM & 0.991 & 0.973 & $+0.286\ [0.233, 0.340]$ & 0.255 & $-0.431\ [-0.490, -0.374]$ \\
\bottomrule
\end{tabular*}
\par\smallskip
\parbox{\linewidth}{\footnotesize Replacing proprioception alone changes concordance by less than 0.001. For the full score (visual MSE $+$ $0.1\times$ proprioceptive MSE), Q and D margins have opposite signs in 84.3\% and 88.8\% of PushT success--failure pairs (DINO-WM, JEPA-WM) and in 94.3\% and 92.8\% on Wall, averaged equally over mixed pools.}
\end{table}

Realized scoring ranks candidates better for both models on Wall and for JEPA-WM on PushT (Table~\ref{tab:cross-system-ranking}). On Wall, the visual predictions account for the whole gap. Removing D brings concordance close to the realized level, whereas removing Q lowers it, because Q and D push in opposite directions in most pairs. As in Section~\ref{sec:prediction-preferences}, the direction of the error relative to the goal shapes preferences. On PushT, removing D helps JEPA-WM and has little effect for DINO-WM, so the pattern varies across models and tasks. These analyses examine how fixed predictions enter the score; the models' internal mechanisms are left for future work. In Metaworld, nearly all candidates fail within 30 steps, so this task contributes behavioral evidence only.

\begin{table}[!htb]
\centering
\footnotesize
\caption{Other world models: success after realized first-call scoring. Success is evaluated at the final state of each budget. Wall and PushT execute the realized-score top-10 mean for 30 steps. In Metaworld, realized scores choose the first output, its first 15 steps are executed, and the native planner continues for the rest of the 100-step budget, following the first-call intervention design of Table~\ref{tab:closed-loop-outcomes}. Brackets: adjusted intervals in percentage points.}
\label{tab:cross-system-behavior}
\setlength{\tabcolsep}{3pt}
\begin{tabular*}{\linewidth}{@{\extracolsep{\fill}}l l c c c@{}}
\toprule
Task (horizon) & Model & Native $\to$ realized-score success & Gains / losses & $\Delta$ [adj.] (pp) \\
\midrule
PushT (30) & DINO-WM & $96/150\to97/150$ & 1 / 0 & $+0.67\ [0.00, 2.68]$ \\
PushT (30) & JEPA-WM & $95/150\to99/150$ & 4 / 0 & $+2.67\ [0.00, 5.92]$ \\
Wall (30) & DINO-WM & $61/96\to67/96$ & 6 / 0 & $+6.25\ [1.04, 14.58]$ \\
Wall (30) & JEPA-WM & $72/96\to79/96$ & 8 / 1 & $+7.29\ [0.00, 16.67]$ \\
Metaworld (100) & DINO-WM & $13/48\to14/48$ & 7 / 6 & $+2.08\ [-16.67, 20.83]$ \\
Metaworld (100) & JEPA-WM & $9/48\to20/48$ & 14 / 3 & $+22.92\ [2.08, 43.75]$ \\
\bottomrule
\end{tabular*}
\end{table}

In Metaworld, every final success occurs after the native planner takes over, so realized first-call scoring changes later outcomes (Table~\ref{tab:cross-system-behavior}). Replacing only JEPA-WM's visual predictions raises success from 9/48 to 18/48 ($+18.75$ percentage points, adjusted interval $[-2.08, 39.58]$). On Wall, one mixed pool per model shows that the mean of ten successful elites can still fail. Like Table~\ref{tab:closed-loop-outcomes}, these comparisons use the executed outcomes of every candidate and serve as diagnostics.

\subsection{Deployable changes and controls}
\label{app:deployable}

The changes below act inside the native planner, use only information available at decision time, and require no training. Each is evaluated on the 150 test queries per task, or the 256 TwoRoom episodes of Section~\ref{sec:closed-loop-intervention}, with five planner seeds. The seeds change the candidates that CEM samples while the model stays fixed; for Cube, Reacher, and PushT, the first seed reproduces the native counts in Table~\ref{tab:closed-loop-outcomes}. Success means completing the task within 50 steps, as in Table~\ref{tab:closed-loop-outcomes}.
\begin{itemize}
\item \textbf{Cube output projection.} At every planning call, the output is projected onto the retained component $a_R$ of the first action layer, removing the null-space component $a_N$ that the model never evaluates.
\item \textbf{Reacher context input.} When the planner replans at step 25, the model receives observations at environment steps 15, 20, and 25 and the ten actions executed between them, instead of a single frame. The control repeats the current frame three times with the same past actions. The first call has no past, so all conditions coincide over the first 25 steps.
\item \textbf{PushT online calibration.} When the planner replans, we compare the model's earlier prediction for the executed segment with the observation actually reached. With prior predicted shift $u$ and candidate predicted shift $v$, we add $0.5\,(v^\top u)/(\|u\|_2^2+10^{-8})$ times the prior realized-minus-predicted endpoint residual to each candidate's prediction. The correction uses only past observations and applies to all test episodes.
\item \textbf{TwoRoom reranking with clipped commands.} After the native search, the final 30 elites and their mean are rescored with commands clipped to their executed values, and the best sequence is executed. A control reranks the same sequences with unclipped commands.
\item \textbf{TwoRoom projected CEM.} We project commands onto legal bounds before scoring, updating the CEM sampling distribution, and averaging the final elites.
\end{itemize}
We chose the PushT correction before testing, on 50 development episodes from the training split with one planner seed. Among six candidates (two correction forms, each at three strengths), the rule picked the highest 50-step success and broke ties toward smaller strength. The chosen correction solved 43/50 development episodes, against 44/50 for the native planner. All comparisons and their adjustments were fixed in advance.

\begin{table}[!htb]
\centering
\footnotesize
\caption{Deployable changes: 50-step success (\%) averaged over five planner seeds, with adjusted intervals. Baseline refers to the native planner in the top five rows, to the repeated-frame control in the Reacher control row, and to raw-command reranking in the TwoRoom control row. Per-seed $\Delta$: range of the five single-seed differences. The row marked $\dagger$ is a descriptive control with a nominal 95\% interval. With the first planner seed, native successes match Table~\ref{tab:closed-loop-outcomes} for Cube (72), Reacher (127), and PushT (127).}
\label{tab:deployable}
\setlength{\tabcolsep}{2pt}
\begin{tabular*}{\linewidth}{@{\extracolsep{\fill}}l r c c c c@{}}
\toprule
Task / change & $n$ & Baseline & Changed & $\Delta$ [adj.] (pp) & Per-seed $\Delta$ \\
\midrule
Cube / output projection & 150 & 50.67 & 56.80 & $+6.13\ [2.80, 9.60]$ & $+4.00$~to~$+8.00$ \\
Reacher / context input & 150 & 82.40 & 94.27 & $+11.87\ [8.40, 15.33]$ & $+7.33$ to $+18.00$ \\
PushT / online calibration & 150 & 84.27 & 86.80 & $+2.53\ [0.13, 5.60]$ & $+1.33$ to $+4.00$ \\
TwoRoom / clipped rerank & 256 & 83.52 & 82.73 & $-0.78\ [-2.27, 0.55]$ & $-2.34$ to $+0.78$ \\
TwoRoom / projected CEM & 256 & 83.52 & 71.02 & $-12.50\ [-17.50, -7.81]$ & $-14.06$ to $-11.33$ \\
\midrule
Reacher / context vs.\ repeated$^\dagger$ & 150 & 93.47 & 94.27 & $+0.80\ [-1.20, 2.93]$ & -- \\
TwoRoom / clipped vs.\ raw rerank & 256 & 82.58 & 82.73 & $+0.16\ [-1.33, 1.64]$ & -- \\
\bottomrule
\end{tabular*}
\end{table}

The Cube, Reacher, and PushT changes improve success, and each gain is positive under every planner seed (Table~\ref{tab:deployable}). Repeating the current frame with the same past actions retains most of the Reacher gain (93.47\% versus 94.27\%). Cube projection also raises 25-step success from 49.33\% to 55.60\% ($+6.27$ percentage points, adjusted interval $[3.07, 9.73]$). In TwoRoom, reranking with clipped commands leaves success essentially unchanged, and projected CEM lowers it, also relative to applying the projection only to scoring and output ($-6.09$ percentage points, adjusted interval $[-8.75, -3.67]$). With the first seed, the native planner solves 215/256 TwoRoom episodes, close to the 216/256 of Table~\ref{tab:tworoom-planning}.

\subsection{Independently retrained TwoRoom models}
\label{app:tworoom-seeds}

We trained two TwoRoom models from scratch with seeds 42 and 43, which change weight initialization and data order. Both follow the native LeWM recipe for 10 epochs, and we evaluate the final epoch. The native recipe splits data into training and validation by time window, so the evaluation episodes also appear in training. These models thus measure how the results vary with training randomness.

Each model scores the same 256 first-call candidate pools used for checkpoints A and B (Table~\ref{tab:tworoom-variants}). For closed loop, we use projected CEM (Appendix~\ref{app:deployable}), which applies the projection throughout the search; the canonical-input search of Table~\ref{tab:tworoom-variants} changes only the model input.

\begin{table}[!htb]
\centering
\footnotesize
\caption{Independently retrained TwoRoom models: fixed-pool concordance with raw and clipped commands (164 mixed of 256 pools, by within-25 success), and closed-loop success with projected CEM (five planner seeds). Brackets: intervals adjusted across eight comparisons.}
\label{tab:tworoom-seeds}
\setlength{\tabcolsep}{3pt}
\begin{tabular*}{\linewidth}{@{\extracolsep{\fill}}l c c c c@{}}
\toprule
Seed & Raw $\to$ clipped $C$ & Change [adj.] & Better / worse / same & Realized $-$ raw [adj.] \\
\midrule
42 & $0.738\to0.812$ & $+0.074\ [0.023, 0.122]$ & 120 / 42 / 2 & $+0.090\ [0.039, 0.139]$ \\
43 & $0.726\to0.814$ & $+0.089\ [0.040, 0.139]$ & 119 / 43 / 2 & $+0.103\ [0.053, 0.153]$ \\
\bottomrule
\end{tabular*}
\par\smallskip
\begin{tabular*}{\linewidth}{@{\extracolsep{\fill}}l c c@{}}
\toprule
Training seed / horizon & Native $\to$ projected CEM success (\%) & $\Delta$ [adj.] (pp) \\
\midrule
42 / 25 & $80.62\to65.23$ & $-15.39\ [-21.09, -10.23]$ \\
42 / 50 & $85.08\to72.03$ & $-13.05\ [-18.28, -8.36]$ \\
43 / 25 & $79.14\to65.16$ & $-13.98\ [-19.38, -9.06]$ \\
43 / 50 & $84.84\to70.94$ & $-13.91\ [-19.06, -9.34]$ \\
\bottomrule
\end{tabular*}
\end{table}

Clipping commands before scoring improves fixed-pool ranking in both models, as for checkpoints A and B, while projected CEM lowers closed-loop success in both, as with the public model (Table~\ref{tab:tworoom-seeds}). The two results concern different operations and are reported separately.

\subsection{Cube action-encoder retraining}
\label{app:cube-architecture}

We retrained Cube models from scratch at two seeds with three action encoders: the original encoder, which maps each 25-dimensional action block to 10 dimensions; a full encoder that keeps all 25 dimensions; and a restricted 25-dimensional encoder whose input first passes through the public model's 10-dimensional retained component, so that it sees only what the original encoder sees. All six models share the training data, objective, and budget. Retrained original encoders learn their own 10-dimensional maps, so their ignored directions differ from those of the public model.

\paragraph{Response and prediction.} We test 750 action pairs from the 150 test queries. The two actions in each pair differ only in the public model's null-space component, and 105 pairs differ in step-25 success. For each model, we compare the predicted change between the paired endpoints, $\Delta_{\mathrm{pred}}$, with the realized change, $\Delta_{\mathrm{real}}$, both in the model's own representation. The ratio $E_\Delta/E_0$, with $E_\Delta=\operatorname{mean}\|\Delta_{\mathrm{pred}}-\Delta_{\mathrm{real}}\|^2$ and $E_0=\operatorname{mean}\|\Delta_{\mathrm{real}}\|^2$, equals 1 for a model that predicts no change and falls below 1 as the predicted change moves toward the realized one.

\begin{table}[!htb]
\centering
\footnotesize
\caption{Cube action-encoder retraining. Top: response to the 750 null-space pairs and change-prediction error relative to predicting no change (nominal 95\% intervals). Bottom: 50-step success over 150 queries and five planner seeds (750 runs per model; 4,500 in total), with differences and adjusted intervals in percentage points.}
\label{tab:cube-architecture}
\vspace{3pt}
\setlength{\tabcolsep}{3pt}
\begin{tabular*}{\linewidth}{@{\extracolsep{\fill}}l c c c@{}}
\toprule
Encoder & First-layer response (mean L2) & Pairs with changed prediction & $E_\Delta/E_0$ [95\%] \\
\midrule
Public original & $3.1\times10^{-7}$ & 0 / 750 & $1.000\ [1.000, 1.000]$ \\
Original, seed 42 & 0.686 & ---$^\ast$ & $1.001\ [0.995, 1.008]$ \\
Original, seed 43 & 0.636 & ---$^\ast$ & $1.004\ [1.000, 1.008]$ \\
Full, seed 42 & 1.218 & 750 / 750 & $1.000\ [0.995, 1.004]$ \\
Full, seed 43 & 1.164 & 750 / 750 & $1.007\ [1.003, 1.013]$ \\
Restricted, seed 42 & $4.3\times10^{-7}$ & 0 / 750 & $1.000\ [1.000, 1.000]$ \\
Restricted, seed 43 & $4.3\times10^{-7}$ & 0 / 750 & $1.000\ [1.000, 1.000]$ \\
\bottomrule
\end{tabular*}
\par\smallskip
\begin{tabular*}{\linewidth}{@{\extracolsep{\fill}}l c c c c c c@{}}
\toprule
Seed & Original & Full & Restricted & Full $-$ original & Restricted $-$ original & Full $-$ restricted \\
\midrule
42 & 52.27\% & 51.73\% & 49.87\% & $-0.53\ [-4.93, 3.73]$ & $-2.40\ [-6.93, 2.00]$ & $+1.87\ [-2.40, 6.27]$ \\
43 & 52.80\% & 49.87\% & 49.73\% & $-2.93\ [-7.87, 2.00]$ & $-3.07\ [-7.87, 1.73]$ & $+0.13\ [-4.13, 4.27]$ \\
\bottomrule
\end{tabular*}
\par\smallskip
\parbox{\linewidth}{\footnotesize $^\ast$Not listed on the same criterion because retrained original encoders learn different 10-dimensional maps. A prediction pair counts as changed when any coordinate satisfies $|z'_j-z_j|>10^{-4}+10^{-5}|z_j|$. Ratios are computed within each model's representation.}
\end{table}

Both full encoders respond to all 750 pairs, whereas the restricted encoders, like the public one, respond to none beyond numerical tolerance, so the action encoder determines which differences the model can register (Table~\ref{tab:cube-architecture}). Registering a difference is separate from predicting its effect: neither full model improves change prediction over predicting no change (ratios 1.000 and 1.007), and neither shows a reliable 50-step success gain over the matched retrained encoder.

\paragraph{Endpoint images.} Endpoint images were rendered again from the stored physical end states. For two of the 1,500 endpoints, the new renderings reproduce the public model's stored representations less closely than our tolerance allows, so we used the earlier renderings of the same states. This choice relies on the public model's representations, was fixed before the retrained models were evaluated, and applies to all models. Using the new renderings for these two endpoints as well changes every ratio by at most $2.5\times10^{-9}$.

\subsection{Training-based repairs for TwoRoom and PushT}
\label{app:training-repairs}

Here we test whether retraining can fix the TwoRoom and PushT mechanisms; Appendix~\ref{app:cube-architecture} covers Cube.

\paragraph{TwoRoom.} Execution clips each command component to $[-1,1]$, but the model sees the unclipped command, so commands that execute identically receive different predictions (Section~\ref{sec:physical-distinctions}). To teach the model that such commands are equivalent, we fine-tuned its action encoder and predictor from the public weights on data augmented with commands that exceed the bounds but clip to the original ones. A matched control was fine-tuned in the same way on the original commands. Both were trained at two seeds and evaluated on the 256 planning-study episodes with five planner seeds. Augmentation lowers 50-step success relative to the control, by 3.52 percentage points at seed 42 (adjusted interval $[-7.34, -0.08]$) and by 2.19 at seed 43 ($[-5.59, 0.94]$).

\paragraph{PushT.} Term $B$ measures whether the prediction error points along the goal difference left after the orientation edit, and it distorts preferences between candidates (Section~\ref{sec:physical-factor-scoring}). We tried two ways to reduce its effect. The first fine-tunes the predictor with an extra normalized directional loss $(e^\top d)^2/(\|d\|_2^2+\epsilon)$ at weights $0.01$, $0.1$, and $1$; a control is fine-tuned in the same way with the prediction loss alone. The second trains a small head that predicts $B$ from the model's features and subtracts it from the score; edited references are needed only during training, and ineligible candidates take target $0$ for both the extra loss and the head. Before any test evaluation, each variant had to exceed the public model's 50-step success on 64 development episodes, and the $B$-loss variants also had to exceed the control. Fine-tuning itself helps: the control solves 58/64 episodes, against 53/64 for the public model. Two $B$-loss variants also exceed the public model (56/64 and 57/64) but stay below the control, and the third variant and the head solve 51/64. The $B$ loss therefore adds no further gain on these episodes, and no variant advanced to testing. This rule is stricter than the one used for the training-free calibration in Appendix~\ref{app:deployable}, which selected the best of six candidates on the development set.

\FloatBarrier

%% file: main.bbl
\begin{thebibliography}{34}
\providecommand{\natexlab}[1]{#1}
\providecommand{\url}[1]{\texttt{#1}}
\expandafter\ifx\csname urlstyle\endcsname\relax
  \providecommand{\doi}[1]{doi: #1}\else
  \providecommand{\doi}{doi: \begingroup \urlstyle{rm}\Url}\fi

\bibitem[Arai et~al.(2025)Arai, Ishihara, Takahashi, and
  Yamaguchi]{arai2024actbench}
Hidehisa Arai, Keishi Ishihara, Tsubasa Takahashi, and Yu~Yamaguchi.
\newblock {ACT-Bench: Towards Action Controllable World Models for Autonomous
  Driving}.
\newblock In \emph{ICLR Workshop on World Models}, 2025.
\newblock \doi{10.48550/arXiv.2412.05337}.
\newblock URL \url{https://arxiv.org/abs/2412.05337}.

\bibitem[Boylan \& Hokamp(2026)Boylan and Hokamp]{boylan2026nogaussian}
Jack Boylan and Chris Hokamp.
\newblock {No Gaussian Required: Contrastive Inverse Dynamics for JEPA World
  Models}.
\newblock \emph{arXiv preprint arXiv:2608.17542}, 2026.
\newblock URL \url{https://arxiv.org/abs/2608.17542}.

\bibitem[Co et~al.(2026)Co, Hu, Jiao, Cheng, Luo, Xu, Chen, Zhao, Wang, Chi,
  Liu, Chen, Liu, Yuan, Jia, Zhuang, Zhang, Lin, Tan, and
  Zhang]{co2026worldsimprobe}
Peterson Co, Sicheng Hu, Chunxuan Jiao, Hongyang Cheng, Yulin Luo, Yijie Xu,
  Sixiang Chen, Zhongxia Zhao, Zihao Wang, DaFeng Chi, Peidong Liu, YuTong
  Chen, Henghua Liu, Zhihao Yuan, Huizhu Jia, Yuzheng Zhuang, Tianle Zhang,
  Liang Lin, Huajie Tan, and Shanghang Zhang.
\newblock {WorldSimProbe: Diagnosing Simulator Faithfulness in
  Action-Conditioned World Models for Embodied Manipulation}.
\newblock \emph{arXiv preprint arXiv:2608.09298v1}, 2026.
\newblock URL \url{https://arxiv.org/abs/2608.09298v1}.

\bibitem[Farahmand et~al.(2017)Farahmand, Barreto, and
  Nikovski]{farahmand2017valueaware}
Amir-Massoud Farahmand, Andre Barreto, and Daniel Nikovski.
\newblock {Value-Aware Loss Function for Model-based Reinforcement Learning}.
\newblock In \emph{Artificial Intelligence and Statistics}, volume~54 of
  \emph{Proceedings of Machine Learning Research}, pp.\  1486--1494. PMLR,
  2017.
\newblock URL \url{https://proceedings.mlr.press/v54/farahmand17a.html}.

\bibitem[Gan et~al.(2026)Gan, Zeng, Cheng, Song, Tang, and Wang]{gan2026actswm}
Zhenfeng Gan, ZiTong Zeng, Jiajun Cheng, Yeke Song, Yongyi Tang, and Xueqian
  Wang.
\newblock {ActSWM: Action-Sensitive World Models for Long-Horizon Planning in
  Open-World Games}.
\newblock \emph{arXiv preprint arXiv:2607.26712}, 2026.
\newblock \doi{10.48550/arXiv.2607.26712}.
\newblock URL \url{https://arxiv.org/abs/2607.26712}.

\bibitem[Gelada et~al.(2019)Gelada, Kumar, Buckman, Nachum, and
  Bellemare]{gelada2019deepmdp}
Carles Gelada, Saurabh Kumar, Jacob Buckman, Ofir Nachum, and Marc~G.
  Bellemare.
\newblock {DeepMDP: Learning Continuous Latent Space Models for Representation
  Learning}.
\newblock In \emph{International Conference on Machine Learning}, volume~97 of
  \emph{Proceedings of Machine Learning Research}, pp.\  2170--2179. PMLR,
  2019.
\newblock URL \url{https://proceedings.mlr.press/v97/gelada19a.html}.

\bibitem[Grimm et~al.(2020)Grimm, Barreto, Singh, and
  Silver]{grimm2020valueequivalence}
Christopher Grimm, Andre Barreto, Satinder Singh, and David Silver.
\newblock {The Value Equivalence Principle for Model-Based Reinforcement
  Learning}.
\newblock In \emph{Advances in Neural Information Processing Systems},
  volume~33, pp.\  5541--5552, 2020.
\newblock URL
  \url{https://proceedings.neurips.cc/paper/2020/hash/3bb585ea00014b0e3ebe4c6dd165a358-Abstract.html}.

\bibitem[Hu et~al.(2026)Hu, Zheng, and Wang]{hu2026scale}
Jiaming Hu, Yan Zheng, and Tian Wang.
\newblock {SCALE: State-Calibrated Latent Embeddings for JEPA Planning in the
  Right Geometry}.
\newblock \emph{arXiv preprint arXiv:2608.16287v1}, 2026.
\newblock URL \url{https://arxiv.org/abs/2608.16287v1}.

\bibitem[Huang et~al.(2026)Huang, Ding, Wan, Liu, Zhang, Zhang, Chen, Zhang,
  and Huang]{huang2026trajlewm}
Xiaodi Huang, Ziyi Ding, Jingtian Wan, Yuchen Liu, Yuan Zhang, Xiao-Ping Zhang,
  Jiayu Chen, Zhang Zhang, and Tao Huang.
\newblock {Traj-LeWM: Path-Aware World-Model Planning via Latent Trajectory
  Cost}.
\newblock \emph{arXiv preprint arXiv:2608.14125}, 2026.
\newblock \doi{10.48550/arXiv.2608.14125}.
\newblock URL \url{https://arxiv.org/abs/2608.14125}.

\bibitem[Ivashkov et~al.(2026)Ivashkov, Balestriero, and
  Sch{\"o}lkopf]{ivashkov2026sensorimotor}
Petr Ivashkov, Randall Balestriero, and Bernhard Sch{\"o}lkopf.
\newblock {Sensorimotor World Models: Perception for Action via Inverse
  Dynamics}.
\newblock In \emph{Advances in Neural Information Processing Systems
  (NeurIPS)}, 2026.
\newblock URL \url{https://arxiv.org/abs/2606.20104}.

\bibitem[Jiang et~al.(2026)Jiang, Zhao, Chen, and Balkcom]{jiang2026flowmo}
Yitao Jiang, Luyang Zhao, Muhao Chen, and Devin Balkcom.
\newblock {FlowMo-WM: A World Model with Object Momentum and Hidden Ambient
  Drift}.
\newblock \emph{arXiv preprint arXiv:2606.13817}, 2026.
\newblock URL \url{https://arxiv.org/abs/2606.13817}.

\bibitem[Lambert et~al.(2020)Lambert, Amos, Yadan, and
  Calandra]{lambert2020objective}
Nathan Lambert, Brandon Amos, Omry Yadan, and Roberto Calandra.
\newblock Objective mismatch in model-based reinforcement learning.
\newblock In \emph{Proceedings of the 2nd Conference on Learning for Dynamics
  and Control}, volume 120 of \emph{Proceedings of Machine Learning Research},
  pp.\  761--770. PMLR, 2020.
\newblock URL \url{https://proceedings.mlr.press/v120/lambert20a.html}.

\bibitem[Li et~al.(2026)Li, Wang, Qiu, Xiong, and Liu]{li2026beyond}
Liangyu Li, Shengzhi Wang, Libin Qiu, Mingliang Xiong, and Qingwen Liu.
\newblock World model control by trajectory reachability metrics.
\newblock \emph{arXiv preprint arXiv:2605.22164v2}, 2026.
\newblock URL \url{https://arxiv.org/abs/2605.22164v2}.

\bibitem[Liu et~al.(2026)Liu, Wu, Wen, You, Zhang, Hao, Lin, and
  Su]{liu2026djepa}
Shuaijun Liu, Chengyu Wu, Qifu Wen, Feiyang You, Chenglong Zhang, Shuyang Hao,
  Xi~Lin, and Ningxin Su.
\newblock {D-JEPA: A Decision-Aligned Latent World Model}.
\newblock \emph{arXiv preprint arXiv:2609.24749}, 2026.
\newblock URL \url{https://arxiv.org/abs/2609.24749}.

\bibitem[Maes et~al.(2026)Maes, Le~Lidec, Scieur, LeCun, and
  Balestriero]{maes2026leworldmodel}
Lucas Maes, Quentin Le~Lidec, Damien Scieur, Yann LeCun, and Randall
  Balestriero.
\newblock {LeWorldModel}: Stable end-to-end joint-embedding predictive
  architecture from pixels.
\newblock In \emph{Advances in Neural Information Processing Systems
  (NeurIPS)}, 2026.
\newblock \doi{10.48550/arXiv.2603.19312}.
\newblock URL \url{https://arxiv.org/abs/2603.19312}.

\bibitem[Pham \& Bera(2026)Pham and Bera]{pham2026leap}
Phu Pham and Aniket Bera.
\newblock {Latent Energy Action Planning with World Models}.
\newblock \emph{arXiv preprint arXiv:2609.03294}, 2026.
\newblock \doi{10.48550/arXiv.2609.03294}.
\newblock URL \url{https://arxiv.org/abs/2609.03294}.

\bibitem[Pinneri et~al.(2021)Pinneri, Sawant, Blaes, Achterhold, Stueckler,
  Rolinek, and Martius]{pinneri2021icem}
Cristina Pinneri, Shambhuraj Sawant, Sebastian Blaes, Jan Achterhold, Joerg
  Stueckler, Michal Rolinek, and Georg Martius.
\newblock {Sample-efficient Cross-Entropy Method for Real-time Planning}.
\newblock In \emph{Conference on Robot Learning}, volume 155 of
  \emph{Proceedings of Machine Learning Research}, pp.\  1049--1065. PMLR,
  2021.
\newblock URL \url{https://proceedings.mlr.press/v155/pinneri21a.html}.

\bibitem[Quevedo et~al.(2026)Quevedo, Sharma, Sun, Suryavanshi, Liang, and
  Yang]{quevedo2026worldgym}
Julian Quevedo, Ansh~Kumar Sharma, Yixiang Sun, Varad Suryavanshi, Percy Liang,
  and Sherry Yang.
\newblock {WorldGym: World Model as An Environment for Policy Evaluation}.
\newblock In \emph{International Conference on Learning Representations}, 2026.
\newblock URL
  \url{https://proceedings.iclr.cc/paper_files/paper/2026/file/7f5e909ac0324db03506b380c695ffaf-Paper-Conference.pdf}.

\bibitem[Singh et~al.(2021)Singh, Peri, Kim, Kim, and Ahn]{singh2021structured}
Gautam Singh, Skand Peri, Junghyun Kim, Hyunseok Kim, and Sungjin Ahn.
\newblock Structured world belief for reinforcement learning in {POMDP}.
\newblock In \emph{Proceedings of the 38th International Conference on Machine
  Learning}, volume 139 of \emph{Proceedings of Machine Learning Research},
  pp.\  9744--9755. PMLR, 2021.
\newblock URL \url{https://proceedings.mlr.press/v139/singh21a.html}.

\bibitem[Singh(2026)]{singh2026objectivebottleneck}
Joyjeet Singh.
\newblock {The Objective Is the Bottleneck: Latent World Models Encode What
  Their Planners Cannot Use}.
\newblock \emph{arXiv preprint arXiv:2608.12959}, 2026.
\newblock \doi{10.48550/arXiv.2608.12959}.
\newblock URL \url{https://arxiv.org/abs/2608.12959}.

\bibitem[Terver et~al.(2026)Terver, Yang, Ponce, Bardes, and
  LeCun]{terver2026jepawms}
Basile Terver, Tsung-Yen Yang, Jean Ponce, Adrien Bardes, and Yann LeCun.
\newblock What drives success in physical planning with joint-embedding
  predictive world models?
\newblock \emph{Transactions on Machine Learning Research}, 2026.
\newblock \doi{10.48550/arXiv.2512.24497}.
\newblock URL \url{https://arxiv.org/abs/2512.24497}.

\bibitem[Thorpe et~al.(2026)Thorpe, Tretiakov, Hsiao, Low, Li, Iqbal, Bhatt,
  Topcu, and Kumar]{thorpe2026physicallyviable}
Adam~J. Thorpe, Stepan Tretiakov, Cheng-Hsi Hsiao, Su~Ann Low, Xingjian Li,
  Hassan Iqbal, Neel~P. Bhatt, Ufuk Topcu, and Krishna Kumar.
\newblock {Physically Viable World Models: A Case for Query-Conditioned
  Embodied AI}.
\newblock \emph{arXiv preprint arXiv:2605.30542}, 2026.
\newblock \doi{10.48550/arXiv.2605.30542}.
\newblock URL \url{https://arxiv.org/abs/2605.30542}.

\bibitem[Tseng et~al.(2025)Tseng, Gu, Zhang, Mao, Liu, Shkurti, and
  Lin]{tseng2025policyevaluation}
Wei-Cheng Tseng, Jinwei Gu, Qinsheng Zhang, Hanzi Mao, Ming-Yu Liu, Florian
  Shkurti, and Yen-Chen Lin.
\newblock {Scalable Policy Evaluation with Video World Models}.
\newblock \emph{arXiv preprint arXiv:2511.11520}, 2025.
\newblock \doi{10.48550/arXiv.2511.11520}.
\newblock URL \url{https://arxiv.org/abs/2511.11520}.

\bibitem[Vakalis(2026)]{vakalis2026interventiongap}
Donna Vakalis.
\newblock {The Intervention Gap in Latent World Models}.
\newblock \emph{arXiv preprint arXiv:2608.29998}, 2026.
\newblock URL \url{https://arxiv.org/abs/2608.29998}.

\bibitem[Vesessook \& Yang(2026)Vesessook and Yang]{vesessook2026hiddenfailure}
Kanpat Vesessook and Kevin Yang.
\newblock {Hidden Failure Modes in Latent World-Model Planning from Offline
  Data}.
\newblock ICML 2026 DEMO Workshop manuscript, 2026.
\newblock URL
  \url{https://raw.githubusercontent.com/24GUNV/LeWMRO/main/paper.pdf}.

\bibitem[Wang et~al.(2026)Wang, Zuo, Rui, Feng, and
  Li]{wang2026metricalignment}
Jiawei Wang, Yushen Zuo, Ke~Rui, Yichun Feng, and Minglei Li.
\newblock {Decision-Metric Alignment in Latent World Models: Diagnostics and
  Action-Conditioned Objectives for MPC Planning}.
\newblock \emph{arXiv preprint arXiv:2608.18746}, 2026.
\newblock \doi{10.48550/arXiv.2608.18746}.
\newblock URL \url{https://arxiv.org/abs/2608.18746}.

\bibitem[Yan et~al.(2026)Yan, Zhu, Jia, Yin, He, Zhong, Li, Lu, Li, Zhang,
  Chen, Song, Chen, Gao, and Li]{yan2026forward}
Haodong Yan, Jiaguan Zhu, Mingyuan Jia, Ruiqing Yin, Junjie He, Zhide Zhong,
  Junfeng Li, Jinxuan Lu, Hengtao Li, Tianran Zhang, Jiayi Chen, Wenxuan Song,
  Wen Chen, Yuxiang Gao, and Haoang Li.
\newblock Is forward prediction enough? {Physical} state grounding for {JEPA}
  world models.
\newblock \emph{arXiv preprint arXiv:2608.06799}, 2026.
\newblock URL \url{https://arxiv.org/abs/2608.06799}.

\bibitem[Yu et~al.(2026)Yu, Zhang, Sheng, Ren, and
  Lin]{yu2026decisionevaluation}
Yang Yu, Shiyuan Zhang, Yifei Sheng, Haoxiang Ren, and Haoxin Lin.
\newblock {How Should World Models Be Evaluated for Embodied Decision-Making? A
  Decision-Making-Centric Position}.
\newblock \emph{arXiv preprint arXiv:2606.15032}, 2026.
\newblock \doi{10.48550/arXiv.2606.15032}.
\newblock URL \url{https://arxiv.org/abs/2606.15032}.

\bibitem[Yuan et~al.(2026)Yuan, Yuan, Ramtoula, Vierling, Newman, Kunze, Torr,
  and De~Martini]{yuan2026beyondvisual}
Jianhao Yuan, Yu~Yuan, Benjamin Ramtoula, Lukas Vierling, Paul Newman, Lars
  Kunze, Philip Torr, and Daniele De~Martini.
\newblock {Beyond Visual Quality: A Study of Test-Time Planning with World
  Action Models}.
\newblock \emph{arXiv preprint arXiv:2609.24745}, 2026.
\newblock URL \url{https://arxiv.org/abs/2609.24745}.

\bibitem[Zeng et~al.(2026)Zeng, Ren, and Song]{zeng2026phylatent}
Xi~Zeng, Haojie Ren, and Ziying Song.
\newblock {PhyLatent: Learning Dynamics-Relevant Representations for JEPA World
  Models}.
\newblock \emph{arXiv preprint arXiv:2608.05720v1}, 2026.
\newblock URL \url{https://arxiv.org/abs/2608.05720v1}.

\bibitem[Zhang et~al.(2021)Zhang, McAllister, Calandra, Gal, and
  Levine]{zhang2021invariant}
Amy Zhang, Rowan McAllister, Roberto Calandra, Yarin Gal, and Sergey Levine.
\newblock {Learning Invariant Representations for Reinforcement Learning
  without Reconstruction}.
\newblock In \emph{International Conference on Learning Representations}, 2021.
\newblock \doi{10.48550/arXiv.2006.10742}.
\newblock URL \url{https://arxiv.org/abs/2006.10742}.

\bibitem[Zhang et~al.(2026)Zhang, Wang, Guan, Yang, Shi, Zong, Yi, Chao, Chen,
  Yang, Bao, Yu, Zhou, and Xu]{zhang2026deltajepa}
Zhenghao Zhang, Yuanxiang Wang, Zhenyu Guan, Yujia Yang, Bingkang Shi, Tianyu
  Zong, Hongzhu Yi, Guoqing Chao, Xingchen Chen, Tiankun Yang, Chenxi Bao, Tao
  Yu, Jingjing Zhou, and Jungang Xu.
\newblock Delta-{JEPA}: Learning action-sensitive world models via latent
  difference decoding.
\newblock \emph{arXiv preprint arXiv:2606.31232}, 2026.
\newblock \doi{10.48550/arXiv.2606.31232}.
\newblock URL \url{https://arxiv.org/abs/2606.31232}.

\bibitem[Zhou et~al.(2025)Zhou, Pan, LeCun, and Pinto]{zhou2025dinowm}
Gaoyue Zhou, Hengkai Pan, Yann LeCun, and Lerrel Pinto.
\newblock {DINO-WM}: World models on pre-trained visual features enable
  zero-shot planning.
\newblock In \emph{Proceedings of the 42nd International Conference on Machine
  Learning}, volume 267 of \emph{Proceedings of Machine Learning Research},
  pp.\  79115--79135. PMLR, 2025.
\newblock URL \url{https://proceedings.mlr.press/v267/zhou25t.html}.

\bibitem[Zhu et~al.(2026)Zhu, Penachio, Mukherjee, and
  Jonelagadda]{zhu2026spectraltarget}
Penghao Zhu, Salvatore Penachio, Kaustav Mukherjee, and Aneesh Jonelagadda.
\newblock {Spectral-Target Physical Latent Structuring for JEPA-Style World
  Models}.
\newblock \emph{arXiv preprint arXiv:2609.04264}, 2026.
\newblock URL \url{https://arxiv.org/abs/2609.04264}.

\end{thebibliography}
